\pdfoutput=1
\documentclass[10pt]{article}
\usepackage{squirrel-report}
\usepackage{squirrel-visuals}
\usepackage{float,needspace,wrapfig}
\newcommand{\ourmodel}{LAM-MathDiag\xspace}
\newcommand{\newbench}{MathTrace\xspace}

\newcommand{\reporttitle}{\ourmodel: A Large Multimodal Model for Evidence-Grounded Error Diagnosis in Math Education}

\newcommand{\reportdate}{December 2026}
\begin{document}
\thispagestyle{plain}
\noindent\hbox{}\vspace*{-17mm}
\begin{reportcard}
\includegraphics[width=3.0cm]{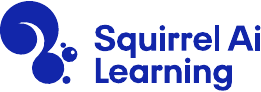}\hfill{\small\sffamily\color{SquirrelBlue}TECHNICAL REPORT}
\par\vspace{2.2mm}
{\LARGE\bfseries\raggedright\color{SquirrelBlue}\reporttitle\par}
\vspace{2.4mm}
{\bfseries Hao Wu, Zhenhong Zhou, Zherui Li, Tianlong Xu, Haoyang Li, Xing Fan, Qingsong Wen\textsuperscript{\dag}}\par
\vspace{0.8mm}
{\normalsize Squirrel Ai Learning}\par
\vspace{0.8mm}
{\footnotesize\color{black!72}\reportdate\quad\textbar\quad\textsuperscript{\dag}Correspondence: \href{mailto:qingsongedu@gmail.com}{qingsongedu@gmail.com}}\par
\vspace{2.0mm}
{\small\textbf{Abstract}\quad Multimodal mathematical error diagnosis and instructional feedback remain challenging for frontier large language models: despite strong problem-solving accuracy, existing models struggle to ground error localization in visible handwritten work and diagrams, deliver targeted remediation, and undergo verifiable pedagogical evaluation. To address these gaps, we introduce \precdu, a six-dimension, 18-criterion evaluation framework with full-score gates; \newbench, a multimodal benchmark of 1,419 real-world K--12 student submissions; and \ourmodel, a 27B multimodal model specialized for mathematical error diagnosis. \ourmodel combines \emph{Evidence-First SFT} to establish a fact-anchored five-field diagnostic schema, \emph{HG-PRECDU-GRPO} to strengthen dual verification and transferable prevention rules via local symbolic and rubric verification without external APIs, and \emph{Harness-in-the-Loop Data RSI} to mine and repair residual failures offline before distilling them into standalone weights. Across a six-benchmark, 8,718-problem dual-judge suite (GLM-5.3-Flash and DeepSeek-V4.1-Flash, validated by a 1,230-item human audit with over 95\% approval for both judges), \ourmodel achieves a 72.8 dual-judge average---ranking second among 18 models and outperforming the strongest open-source baseline by 22.0 points---sweeps first place across all four featured views under GLM-5.3-Flash (77.9 overall), and ranks first under both judges on DrawEduMath (63.0, +8.1 over second place) and \newbench (81.1).\par
}
\vspace{1.5mm}
\par
\vspace{1.4mm}
{\footnotesize\begin{tabular}{@{}l@{\hspace{2.6mm}}l@{\hspace{3.5mm}}c@{\hspace{3.5mm}}l@{}}
\textbf{Homepage} & \href{https://ai-for-edu.github.io/LAM-MathDiag/}{\texttt{https://ai-for-edu.github.io/LAM-MathDiag/}} & {\color{black!35}\textbar} & \textbf{GitHub}\ \href{https://github.com/ai-for-edu/LAM-MathDiag}{\texttt{ai-for-edu/LAM-MathDiag}}\\[0.4mm]
\textbf{Hugging Face} & \href{https://huggingface.co/easylearning/LAM-MathDiag}{\texttt{https://huggingface.co/easylearning/LAM-MathDiag}} & {\color{black!35}\textbar} & \textbf{Demo}\ \href{https://huggingface.co/spaces/easylearning/LAM-MathDiag-Demo}{\texttt{LAM-MathDiag-Demo}}
\end{tabular}}
\end{reportcard}
\vspace{2.5mm}
\begin{figure}[H]
  \centering
  \setlength{\abovecaptionskip}{6pt}
  \setlength{\belowcaptionskip}{0pt}
  \includegraphics[width=\linewidth]{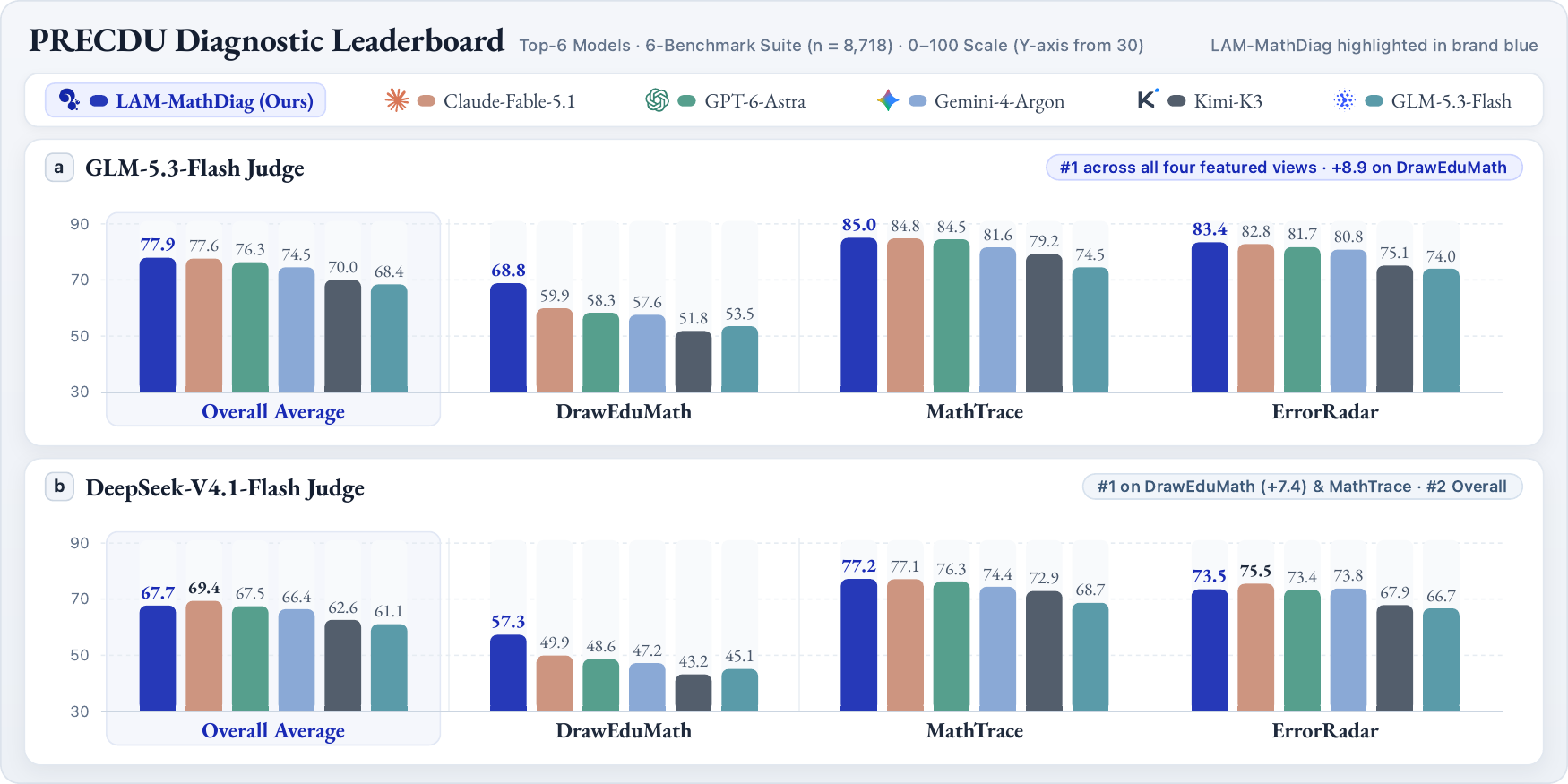}
  \caption{PRECDU mathematical error diagnosis leaderboard (0--100 scale, \(n = 8{,}718\)) under \textbf{(a)}~GLM-5.3-Flash and \textbf{(b)}~DeepSeek-V4.1-Flash judges, showing the top-6 models on the six-benchmark overall average, DrawEduMath, \newbench, and ErrorRadar.}
  \label{fig:overview-leaderboard}
\end{figure}

\clearpage
\section{Introduction}

\begingroup
\parfillskip=0pt plus 0.24\linewidth
Large language models (LLMs) and multimodal foundation models achieve remarkable progress in mathematical reasoning and competition problem solving, driving growing adoption across homework grading, worked-error analysis, and personalized tutoring.
In mathematics education, however, what determines whether a student actually masters a concept is rarely whether an AI tutor can compute the standard solution on its own, but whether it can inspect the student's actual work, pinpoint where and why reasoning breaks down, and deliver feedback that supports self-correction and transfer \citep{daheim-etal-2024-stepwise}.
Compared with forward problem solving, \emph{mathematical error diagnosis} serves as the critical bridge from models that solve mathematics to models that teach effectively.

Strong problem-solving accuracy does not automatically translate into reliable error diagnosis \citep{imran2026catchingcorrectanswertrap}.
Whereas problem solving searches forward from complete premises to a correct answer, error diagnosis requires reconstructing a learner's reasoning backward from partial, noisy, and often handwritten multimodal submissions.
Even frontier proprietary systems exhibit three recurring failure modes on authentic student work:
\ding{182}~\emph{ungrounded attribution}, where models bypass the student's scratchwork to solve the problem independently, fabricate unseen intermediate steps, or falsely flag valid work as wrong;
\ding{183}~\emph{coarse localization}, where models note only that the final answer is incorrect without isolating the earliest verifiable deviation and its underlying mechanism; and
\ding{184}~\emph{low instructional utility}, where responses present a generic worked solution without testing why the student's original answer fails or offering a reusable rule to prevent future mistakes.
When inputs move from clean text to handwritten scratchwork paired with problem diagrams, these limitations intensify sharply: on DrawEduMath \citep{baral-etal-2025-drawedumath}, general-purpose frontier models experience a steep drop in performance, and a gap of more than 20 points separates open-source baselines from leading proprietary systems.

This capability gap reflects two structural bottlenecks in evaluation and post-training.
On the \emph{evaluation} side, existing benchmarks largely rely on coarse error-category labels, holistic single-scalar ratings, or item-specific checklists that do not generalize across problems \citep{yan-etal-2026-errorradar,Chen_2026_CVPR,srinivasa2025tutorbenchbenchmarkassesstutoring}, making it difficult to verify whether an explanation covers the full instructional chain from evidence grounding to error verification and transfer; moreover, large-scale multimodal benchmarks drawn from authentic classroom submissions remain scarce.
On the \emph{training} side, naive supervised fine-tuning (SFT) on free-form explanations encourages ungrounded speculation while full-parameter updates risk eroding fine-grained handwritten perception.
In reinforcement learning (RL), scalar rewards are easily exploited by fluent yet inaccurate rhetoric, high-order revision behaviors rarely emerge under standard exploration, and unconstrained thinking traces frequently drift into length truncation; meanwhile, repeated optimization on a static problem pool quickly hits variance saturation.

To address these challenges systematically, we establish a unified framework spanning verifiable evaluation, authentic multimodal benchmarking, and evidence-grounded post-training.
For evaluation, we introduce \precdu (Section~\ref{sec:evaluation}), a structured diagnostic rubric that follows a teacher's instructional workflow across six dimensions (\emph{Understanding} \subtag{PRECDUU}{U}, \emph{Diagnosis} \subtag{PRECDUD}{D}, \emph{Correctness} \subtag{PRECDUC}{C}, \emph{Explanation} \subtag{PRECDUE}{E}, \emph{Revision} \subtag{PRECDUR}{R}, and \emph{Presentation} \subtag{PRECDUP}{P}), comprising 18 criteria scored on a unified 0--4 hierarchy with explicit full-score gates (\textsf{G1}/\textsf{G2}).
Alongside \precdu, we construct \newbench, a multimodal benchmark of 1,419 real-world K--12 student submissions spanning 37 fine-grained error categories, and combine it with five public benchmarks into an 8,718-problem evaluation suite (7,656 multimodal and 1,062 text-only items).
To ensure reliable, low-bias automated grading at scale, every model output is scored independently by two judge families (GLM-5.3-Flash and DeepSeek-V4.1-Flash), validated through a stratified human audit of 1,230 paired items (2,460 human--judge reviews) achieving over 95\% expert approval for both judges.

For model development, we build \ourmodel atop Qwen3.8-27B (a dense vision-language model with 27B language parameters), specializing it for mathematical error diagnosis via a three-stage post-training pipeline (Section~\ref{sec:training-pipeline}):
\ding{182}~\emph{Evidence-First SFT} partitions raw candidates through an independent three-way fact audit (adopt, rewrite, hold out) and trains vision-frozen low-rank adapters under assistant-only supervision to emit an ordered five-field diagnostic JSON (\texttt{answer\_status} \(\to\) \texttt{observed\_evidence} \(\to\) \texttt{first\_error} \(\to\) \texttt{correction} \(\to\) \texttt{student\_explanation}), anchoring judgments in visible work while preserving native \texttt{<think>} deliberation;
\ding{183}~\emph{HG-PRECDU-GRPO} combines a four-round curriculum annealing guided scaffolds into pure on-policy rollouts, zero-API local symbolic and frozen rubric verification, an anti-hallucination evidence-gated advantage circuit that caps positive pedagogical credit whenever status or format fails, deficit-adaptive channel weighting, and asymmetric token-level DAPO updates to strengthen dual verification (\subtag{PRECDUR}{R2}) and transferable prevention rules (\subtag{PRECDUR}{R3}) while curbing redundant thinking and truncation; and
\ding{184}~\emph{Harness-in-the-Loop Data RSI} mines residual failure modes offline using visual cropping (\texttt{crop\_zoom}), formal scene binding (\texttt{scene\_bind}), and a \texttt{SymPy} execution sandbox to synthesize paired buggy-versus-control frontier variants that pass an anti-collapse gate and distill back into standalone policy weights with zero deployment tool overhead.

Systematic evaluation across 18 proprietary and open-source models (Figure~\ref{fig:overview-leaderboard} and Table~\ref{tab:precdu-leaderboard}) demonstrates the effectiveness of this approach.
On the 8,718-problem dual-judge suite, \ourmodel achieves an overall average of 72.8, ranking second among all 18 models, surpassing the strongest open-source baseline by 22.0 points, outperforming GPT-6-Astra and Gemini-4-Argon, and closing to within 0.7 points of Claude-Fable-5.1.
Under GLM-5.3-Flash, \ourmodel sweeps first place across the overall average (77.9) and all four featured views; under the stricter DeepSeek-V4.1-Flash judge, it ranks second overall (67.7) while retaining first place on both DrawEduMath (63.0 dual-judge mean, +8.1 over second place) and \newbench (81.1 dual-judge mean).
In the human consistency audit, \ourmodel further attains 97.6\% joint human approval and 100.0\% inter-judge audit agreement.
These results confirm that aligning multimodal models directly around visible diagnostic evidence and fine-grained pedagogical value enables open-scale systems to rival or surpass frontier proprietary models on authentic mathematical error diagnosis.

Our main contributions are summarized as follows:
\begin{itemize}
  \item \textbf{Verifiable diagnostic evaluation framework and leaderboard:} We introduce the six-dimension, 18-criterion \precdu rubric with hierarchical 0--4 scoring and full-score gates, benchmark 18 frontier and open-source models across 8,718 problems under dual LLM judges, and validate grading reliability via a 1,230-item human audit (Section~\ref{sec:evaluation}).
  \item \textbf{Authentic multimodal classroom benchmark:} We construct and release \newbench, comprising 1,419 real-world K--12 multimodal student submissions with paired problem figures, handwritten work, and 37 fine-grained error categories (Section~\ref{sec:data}).
  \item \textbf{Evidence-grounded post-training pipeline and specialized model:} We develop \ourmodel (27B) via Evidence-First SFT, HG-PRECDU-GRPO, and Harness-in-the-Loop Data RSI, achieving frontier-tier performance overall and state-of-the-art results on handwritten multimodal error diagnosis (Section~\ref{sec:training-pipeline}).
\end{itemize}
\par
\endgroup

\section{Related Work}
\subsection{AI for Education}
Educational AI research extends subject-knowledge assessment to the study of instructional behavior \citep{lu2022learnexplainmultimodalreasoning,das-etal-2024-exams,Ye_2026}.
One line of work adapts language models for teaching, shifting the training objective from producing answers toward supporting learning through dialogue~\citep{wang2026large,dan2023educhatlargescalelanguagemodelbased,learnlmteam2025learnlmimprovinggeminilearning,NEURIPS2024_9bae399d,macina-etal-2023-mathdial,liang2026omnieduopenfoundationmodels}.
Agent-based approaches place this instructional behavior within tutoring interactions, where teaching decisions depend on the learner \citep{chu-etal-2025-llm,ijcai2026p875,xu2024eduagentgenerativestudentagents,maidment-etal-2026-simulating,chen2026agentsreadyteachmultistage,lee2026educlawbenchlonghorizonbenchmarkpedagogical,li-etal-2026-longtutor}.
This shift motivates rubric-based evaluation of how models support learners rather than whether they answer correctly \citep{macina-etal-2025-mathtutorbench,srinivasa2025tutorbenchbenchmarkassesstutoring,maurya-etal-2025-unifying,liu-etal-2026-discerning,yang-etal-2026-mmtutorbench}.
The validity of such evaluation depends on how well the interaction setting represents learners and how its scores measure teaching quality \citep{scarlatos-etal-2026-simulated,choi-kim-2026-interactive,pmlr-v339-sharma26a}.
Studies of learning in educational settings provide a complementary perspective by examining learner outcomes beyond model performance \citep{wang2026tutorcopilothumanaiapproach,Bastani_2025,Deslauriers_2019,Koedinger_2023,Berkowitz_2015}.
The field thus moves toward interactive tutoring evaluated in terms of student learning outcomes.

\subsection{Mathematical Capabilities}
Research on mathematical language models develops reasoning procedures that can be trained or checked beyond the final answer \citep{cobbe2021trainingverifierssolvemath,wei2023chainofthoughtpromptingelicitsreasoning,lewkowycz2022solvingquantitativereasoningproblems,shao2024deepseekmathpushinglimitsmathematical,gao2023palprogramaidedlanguagemodels}.
Benchmarks assess the resulting competence across levels of mathematical difficulty, extending from school mathematics to research problems \citep{hendrycks2021measuringmathematicalproblemsolving,he-etal-2024-olympiadbench,liu-etal-2024-mathbench,chen-etal-2023-theoremqa,glazer2025frontiermathbenchmarkevaluatingadvanced}.
Multimodal evaluation adds the challenge of grounding mathematical reasoning in visual input, including students' handwritten work \citep{lu2024mathvistaevaluatingmathematicalreasoning,wang2024measuringmultimodalmathematicalreasoning,Wang_2025_CVPR,baral-etal-2025-drawedumath}.
For educational use, the scope also extends from solving given problems to relating mathematical tasks to instructional content \citep{lucy-etal-2024-mathfish,Zhang_2026}.
Formal and symbolic approaches pursue verifiable reasoning by constraining how mathematical derivations are constructed and checked \citep{Trinh_2024,JMLR:v26:25-1654,zheng2022minif2fcrosssystembenchmarkformal,ren2025deepseekproverv2advancingformalmathematical,Hubert_2025}.
Mathematical discovery moves beyond solving specified problems to searching for mathematical relationships or procedures \citep{Davies_2021,Romera_Paredes_2023,Fawzi_2022}.
Process-oriented evaluation examines how solutions are obtained, while robustness studies test whether success reflects the underlying mathematics \citep{lightman2023letsverifystepstep,zheng2025processbenchidentifyingprocesserrors,mirzadeh2025gsmsymbolicunderstandinglimitationsmathematical,qiao-etal-2025-math}.
Mathematical competence therefore requires valid and verifiable reasoning steps, which final-answer accuracy alone cannot fully establish.

\subsection{Student Error Diagnosis}
Student diagnosis treats observed performance as evidence about underlying knowledge rather than a complete measure of understanding \citep{Wang_2020,Banerjee_2025,Reyna_2023}.
One evaluation approach identifies where reasoning fails in student work \citep{mcnichols2023algebraerrorclassificationlarge,yan-etal-2026-errorradar,nath-etal-2025-vision,li2024evaluatingmathematicalreasoninglarge,park-etal-2026-beyond,song2026mllmsreadstudentsminds,Chen_2026_CVPR,kim2026benchmarkinglargelanguagemodels}.
Misconception-oriented approaches instead examine the reasoning patterns that can explain those failures \citep{sonkar-etal-2024-malalgoqa,rittle-johnson-etal-2025-detecting,chen-etal-2026-malrulelib,zhang-etal-2026-misconceptionbench}.
Diagnostic methods incorporate pedagogical knowledge during inference or through training supervision \citep{jiang2025llmsmathematicalreasoningmistakes,yan-etal-2025-mathagent,vanduc2025miragemisconceptiondetectionretrievalguided,mitton2026misconceptiondiagnosisstudenttutordialogue,ross2025learningmakemistakesmodeling}.
Feedback-oriented research connects diagnosis to remediation by grounding instructional responses in an analysis of the student's solution \citep{daheim-etal-2024-stepwise,wang-etal-2024-bridging,srivatsa-etal-2025-llms-spot}.
Evaluation studies nevertheless show that apparent task success can obscure failures to interpret student reasoning, making diagnosis sensitive to how evidence is processed and scored \citep{imran2026catchingcorrectanswertrap,lucy-etal-2026-aftermath,seong-etal-2026-vlms,lee-etal-2026-misconceptdialogue}.
To this end, we believe that it is very important to address these evaluation concerns with a novel structured rubric for mathematical error diagnosis.

\section{Diagnostic Evaluation}
\label{sec:evaluation}

\begingroup
\parfillskip=0pt plus 0.24\linewidth
Error diagnosis is an important task in mathematics education.
However, a comprehensive evaluation is still needed to better assess the mathematics error diagnoses produced by LLMs.
We introduce the \precdu (Presentation, Revision, Explanation, Correctness, Diagnosis, and Understanding) evaluation rubric, which provides a coverage structure of six dimensions encompassing eighteen criteria to ensure breadth of evaluation.
We further design a multi-level scoring scheme for verifiable diagnosis quality assessment.
With \precdu, we evaluate existing state-of-the-art open-source and closed-source models and construct a comprehensive leaderboard across K--12 and college mathematical error diagnosis tasks.

\par
\endgroup

\subsection{Mathematical Error Diagnosis}
\begingroup
\parfillskip=0pt plus 0.24\linewidth
When a student's solution contains an error, diagnosing it requires mathematical effort beyond solving the problem itself.
A worked solution can describe how to obtain the correct answer while leaving open why the student fails to do so, whereas targeted diagnostic feedback directly affects student learning progress.
The same principle can be transferred to AI tutoring: a strong model may solve the problem correctly, yet offer feedback that does not reflect the knowledge points that students are really unclear about \citep{daheim-etal-2024-stepwise}.
This gap motivates our central question: how can we design a rubric to comprehensively evaluate the quality of mathematical error diagnosis in LLM-based mathematics education?
To answer this question, we first examine the diagnostic setting in mathematics education and then formalize the error-diagnosis task for large language models.
\par
\endgroup

\subsubsection{Diagnostic Setting}\label{subsubsec:diagnostic-setting}
\begingroup
\parfillskip=0pt plus 0.24\linewidth
In mathematics education, diagnosing a student's error requires distinguishing where a solution goes wrong from why it happens.
While written work shows the exact step where a student's reasoning breaks down \citep{Movshovitz_Hadar_1987}, previous diagnostic studies reveal that errors can come from very different difficulties, such as misinterpreting the problem versus making a procedural mistake \citep{_Ken_Clements_1980}.
For example, a mistake that appears in a calculation may actually originate from how the student understood the problem.
If a teacher only corrects a student's calculation error, that underlying misunderstanding of the relevant mathematical knowledge points remains unaddressed and can easily resurface.

Identifying a possible cause requires the teacher to reconstruct enough of the student's thought to explain how it produces the observed result.
This requires knowledge of the mathematics underlying the student's procedure, including procedures the teacher would not use to solve the problem \citep{Loewenberg_Ball_2008}.
An error taxonomy can typically guide this interpretation: difficulty extracting information from a representation has different implications from applying a familiar rule beyond its conditions of validity \citep{Radatz_1979}.
However, simply assigning a predefined category is not enough to improve students' mastery of knowledge points and avoid making similar mistakes again.
Furthermore, different reasoning processes can lead to the same observed mistake \citep{Resnick_1989}. 
Therefore, diagnosis must go beyond coarse labels to offer case-specific analysis of the student's work.

Turning such case-specific diagnosis into effective feedback is equally critical for helping students learn.
Studies of teacher noticing show that how a teacher responds depends strongly on how well they interpret the student's strategy \citep{Jacobs_2010}.
High-quality diagnostic feedback returns to the exact point where the student's reasoning broke down, explains why the original step fails, and bridges what remains valid in the student's work to the correct path \citep{S_fstr_m_2023}.
In addition, effective feedback goes beyond fixing the current problem by helping students verify the correction and avoid repeating similar mistakes \citep{Shute_2008}.
In this sense, better error diagnosis enables more effective feedback, helping students understand their mistakes and deepen their mastery of the underlying mathematical concepts and problem-solving methods.
\par
\endgroup

\subsubsection{Task Formulation}
\begingroup
\parfillskip=0pt plus 0.24\linewidth
In the context of AI for Education (AI4Edu), a language model \(M\) takes on the teacher's role in the mathematical error diagnosis task described in Section~\ref{subsubsec:diagnostic-setting}.
Prior work has discussed locating an error in a solution and explaining how it arose \citep{yan-etal-2026-errorradar,song2026mllmsreadstudentsminds}.
This diagnosis can then inform the feedback given to the student \citep{daheim-etal-2024-stepwise,Chen_2026_CVPR}.
In the current AI4Edu setting, although a student's mistake stems from an unobserved underlying cause \(h^*\), the model receives only the mathematics problem \(q\) and the available student solution \(s\), trying to diagnose the errors and give personalized guidelines.
Conceptually, we formalize this diagnostic mapping from inputs to structured outputs as
\[
  (q,s)\xrightarrow{\;M\;}(e,\mathcal H_e,f).
\]

Here, \(e\) denotes the error identified in the solution, and \(\mathcal H_e\) denotes the set of possible causes the model proposes to capture \(h^*\) based on the student's problem-solving process.
In practice, the model communicates these diagnostic components through \(f\), the complete explanation addressed to the student, which also aims to guide the student to revise the solution and verify the correction.
Accordingly, we evaluate the complete student-facing explanation \(f\) directly against the original problem \(q\) and the student solution \(s\).
Because open-ended diagnostic explanations must simultaneously identify the error, explain its cause, and support student revision, evaluating \(f\) reliably across diverse problems requires a structured rubric that goes beyond coarse category labels or a single holistic feedback score \citep{yan-etal-2026-errorradar,Chen_2026_CVPR,srinivasa2025tutorbenchbenchmarkassesstutoring}.
\par
\endgroup

\subsection{Rubric Design}
\begingroup
\parfillskip=0pt plus 0.24\linewidth
To clearly and verifiably evaluate open-ended diagnostic explanations \(f\), the rubric must consider two closely related assessing dimensions: what teaching functions should be covered, and what level of instructional quality should be included.
Comprehensive coverage ensures that critical steps of mathematical error diagnosis are not overlooked, while fine-grained scoring separates only the correct answers from guidance that helps students learn.
Below, we will introduce the \precdu rubric from these two perspectives, detailing its evaluation coverage, its hierarchical scoring resolution, and the final diagnostic scoring framework.
\par
\endgroup

\subsubsection{Pedagogical Coverage}
\begin{figure}[t]
  \centering
  \includegraphics[width=\linewidth]{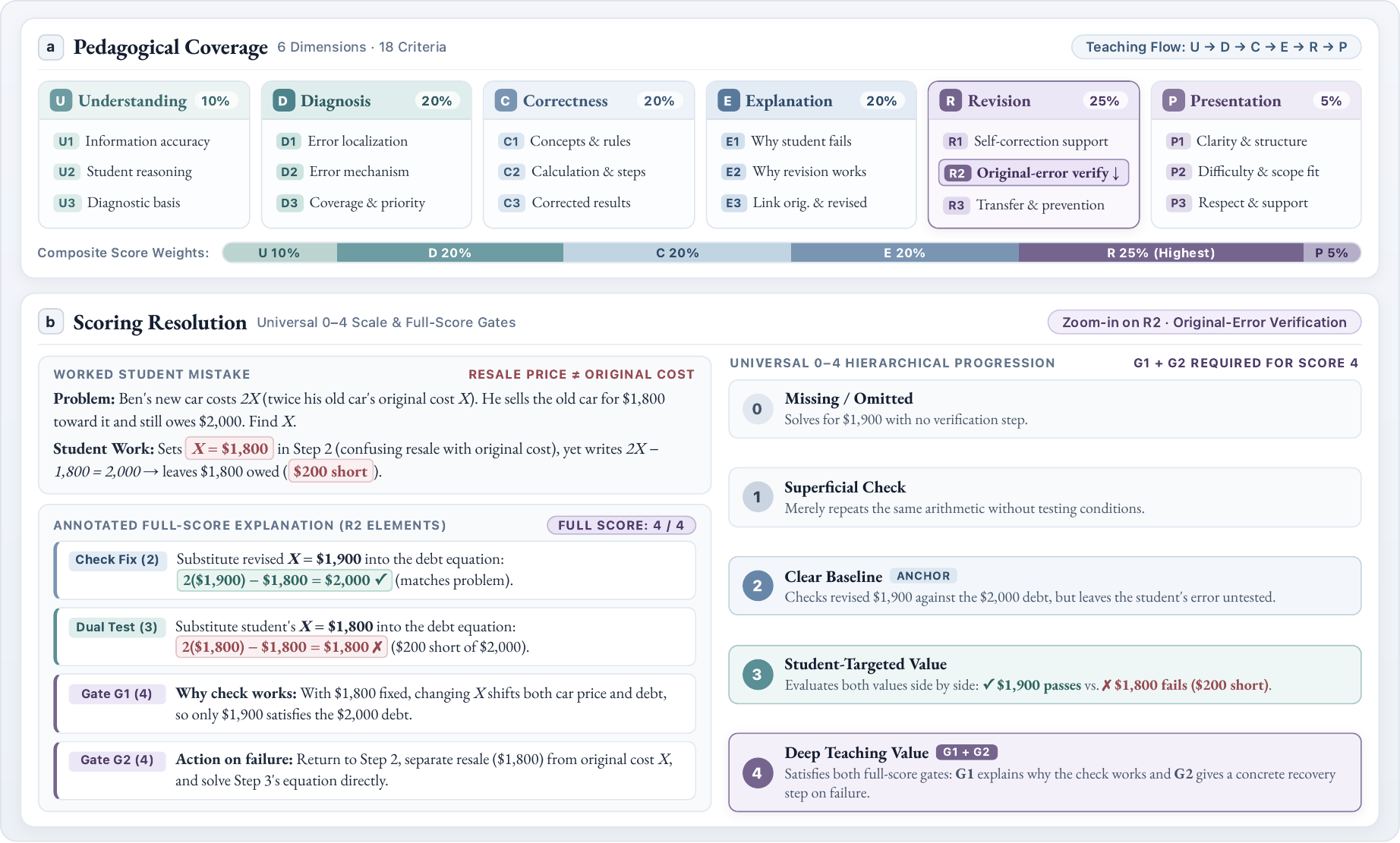}
  \caption{Overview of the PRECDU diagnostic evaluation framework. \textbf{(a)~Pedagogical Coverage:} six weighted evaluation dimensions refined into eighteen criteria along the teaching flow \(\text{U} \to \text{D} \to \text{C} \to \text{E} \to \text{R} \to \text{P}\) with proportional composite weights. \textbf{(b)~Scoring Resolution:} universal 0--4 hierarchical scale with \textsf{G1}/\textsf{G2} full-score gates, illustrated on criterion R2 (\emph{original-error verification}) for a worked student error.}
  \label{fig:precdu-rubric}
\end{figure}

\begingroup
\parfillskip=0pt plus 0.24\linewidth
When multiple diagnoses of the same incorrect solution all offer the right answer, evaluating their quality requires differentiating their teaching value.
Accordingly, excellent evaluation should focus on how an explanation uses mathematical knowledge to guide the student based on their specific solution, thereby helping them avoid repeating the same mistakes in the future.
Existing LLM error diagnosis benchmarks only partially capture this process: holistic feedback scores compress distinct instructional functions into a single rating \citep{Chen_2026_CVPR}, while problem-specific checklists vary in coverage across items \citep{srinivasa2025tutorbenchbenchmarkassesstutoring}.
To construct a unified and comprehensive standard, we design six sequential dimensions following the workflow of a teacher addressing a student's mistake (Figure~\ref{fig:precdu-rubric}), each refined into three criteria according to the core instructional questions it addresses.
\par
\endgroup

\begingroup
\parfillskip=0pt plus 0.24\linewidth
\precduitem{PRECDUU}{U}{Understanding}{The model must first figure out the given mathematics problem and accurately read the student's incorrect response. Consequently, we further expand this dimension and evaluate \subtag{PRECDUU}{U1} \emph{information accuracy} in extracting problem and solution details, \subtag{PRECDUU}{U2} \emph{student reasoning} in reconstructing the problem-solving process, and \subtag{PRECDUU}{U3} \emph{diagnostic basis} in grounding the diagnosis in the student's written work.}

\precduitem{PRECDUD}{D}{Diagnosis}{From the gathered evidence, the model identifies where and why the student fails, assessing \subtag{PRECDUD}{D1} \emph{error localization} of the invalid step, \subtag{PRECDUD}{D2} \emph{error mechanism} of how the mistake arises, and \subtag{PRECDUD}{D3} \emph{coverage and priority} across error relationships to guide subsequent targeted instructional remediation.}

\precduitem{PRECDUC}{C}{Correctness}{The diagnosis itself must be mathematically valid and solve the problem accurately, covering \subtag{PRECDUC}{C1} \emph{concepts and rules} for soundness, \subtag{PRECDUC}{C2} \emph{calculation and reasoning} across intermediate steps, and \subtag{PRECDUC}{C3} \emph{corrected results} to verify the mathematical accuracy and completeness of the final answer.}

\precduitem{PRECDUE}{E}{Explanation}{After building a valid solution, the model should explain the mathematics clearly to the student beyond merely providing the correct reference answer. It examines \subtag{PRECDUE}{E1} \emph{why the student method fails} in clarifying the student's original error, \subtag{PRECDUE}{E2} \emph{why the correct method works} in justifying the valid approach, and \subtag{PRECDUE}{E3} \emph{linking original and revised reasoning} to bridge the student's thought process to the correction.}

\precduitem{PRECDUR}{R}{Revision}{To maximize the educational value of diagnosis, the model should guide the student to correct the mistake and avoid repeating it. Viewed from the student's perspective, the revision dimension evaluates \subtag{PRECDUR}{R1} \emph{self-correction support} on the current problem, \subtag{PRECDUR}{R2} \emph{original-error verification} to confirm the student's mistake is resolved, and \subtag{PRECDUR}{R3} \emph{transfer and prevention} to help prevent similar errors in future problems.}

\precduitem{PRECDUP}{P}{Presentation}{Finally, the explanation must be delivered clearly without causing confusion, evaluating \subtag{PRECDUP}{P1} \emph{clarity and organization} of the response structure, \subtag{PRECDUP}{P2} \emph{difficulty and scope fit} for the learner, and \subtag{PRECDUP}{P3} \emph{respect and support} in maintaining a constructive and encouraging instructional tone.}
\vspace{5pt}
\endgroup

\begingroup
\parfillskip=0pt plus 0.24\linewidth
Together, these six dimensions and eighteen criteria cover the full instructional chain from interpreting student work to supporting error prevention, ensuring \precdu captures effective teaching functions.
\par
\endgroup

\subsubsection{Scoring Resolution}
\begingroup
\parfillskip=0pt plus 0.24\linewidth
Once the evaluation dimensions determine \emph{what} should be assessed, a natural next question is how to judge \emph{how well} an explanation performs on each criterion and assign scores accordingly.
When designing the scoring tiers, the core principle of good error diagnosis is to specify observable differences between adjacent levels so that explanations of varying quality are separated step by step.
Given explaining a problem clearly is no longer difficult for current LLMs, we anchor this clear baseline uniformly at a score of 2 across all criteria.
Explanations that are incomplete, unclear, or fail to address the criterion fall into levels 0 and 1, whereas those that offer more targeted help and deeper instructional value rise into levels 3 and 4.
Every criterion in \precdu follows this unified 0--4 progression, as illustrated in Figure~\ref{fig:precdu-rubric}(b).

Figure~\ref{fig:precdu-rubric}(b) illustrates this progression on \subtag{PRECDUR}{R2} (\emph{original-error verification}), where explanations of the same incorrect student solution diverge sharply across score levels.
At levels 0 and 1, diagnoses stay plain and mechanical, either giving the right answer without any check or repeating the original calculation to confirm it.
Moving up to level 2 introduces a genuine check of the revised answer against the problem conditions, though it leaves the student's original value untested.
Teaching value becomes much clearer at levels 3 and 4.
Under the same debt check, a level-3 response tests both values side by side to expose why the student's answer fails while the revised one holds, and a level-4 response builds on this check so the student knows how to interpret it and recover from a mismatch.
Comparing these tiers directly shows what extra support a student receives at each step, confirming that top scores reward actionable learning help beyond a clear explanation.

To keep discrimination at the top end stable and well-defined, we introduce explicit full-score gates between levels 3 and 4 so that meaningful differences in teaching value at the highest tier are clearly captured.
To avoid relying on a holistic impression, an explanation must satisfy the criterion's required gate conditions to advance from a 3 to a 4.
In the \subtag{PRECDUR}{R2} case shown in Figure~\ref{fig:precdu-rubric}(b), for example, these gates require explaining why the verification check works (\textsf{G1}) and specifying what concrete recovery step to take when the check fails (\textsf{G2}).
With such gates in place, every full score carries a clear, verifiable meaning, allowing evaluators to inspect exactly what diagnostic support an explanation accomplished to earn a 4.
\par
\endgroup

\subsubsection{Diagnostic Scoring Framework}
\begingroup
\parfillskip=0pt plus 0.24\linewidth
Combining the six-dimension pedagogical coverage with the universal 0--4 scoring scale yields a unified diagnostic scoring framework under \precdu.
For every student-facing explanation, all eighteen criteria receive an integer score from 0 to 4, and each dimension \(d \in \{\text{U}, \text{D}, \text{C}, \text{E}, \text{R}, \text{P}\}\) takes the arithmetic mean of its three constituent criteria, \(\bar{s}_d = \frac{1}{3}\sum_{i=1}^{3} s_{d,i}\).
We then aggregate the six dimension means into an overall score on a 0--100 scale using the instructional weights shown in Figure~\ref{fig:precdu-rubric}(a),
\[
  S \;=\; \sum_{d \in \{\text{U},\,\text{D},\,\text{C},\,\text{E},\,\text{R},\,\text{P}\}} w_d \cdot \frac{\bar{s}_d}{4},
\]
where \((w_{\text{U}}, w_{\text{D}}, w_{\text{C}}, w_{\text{E}}, w_{\text{R}}, w_{\text{P}}) = (10, 20, 20, 20, 25, 5)\).
Weighting Revision highest (25\%) alongside Diagnosis, Correctness, and Explanation (20\% each) prioritizes lasting error resolution and prevention.

Aggregating these weighted dimensions supports cross-model comparison, while the eighteen item scores and rationales pinpoint concrete diagnostic weaknesses for targeted model optimization.
\par
\endgroup

\subsection{Model Evaluation}
\begingroup
\parfillskip=0pt plus 0.24\linewidth
Using the \precdu rubric, we compare representative proprietary and open-source LLMs alongside \ourmodel on a suite combining five existing benchmarks with \newbench{}, which we construct from real student submissions.
Below, we detail the evaluation setup, report cross-benchmark performance, and validate automated scoring through a large-scale human consistency audit across the public benchmarks.
\par
\endgroup

\subsubsection{Evaluation Setup}
\begin{wraptable}[11]{r}{0.49\linewidth}
\centering
\vspace{-13pt}
\caption{Overview of the 8,718-problem diagnostic suite across six mathematical error benchmarks.}
\label{tab:eval-datasets}
\vspace{2pt}
\begingroup
\scriptsize
\setlength{\tabcolsep}{3.8pt}
\renewcommand{\arraystretch}{1.12}
\begin{tabular}{@{}lrrr@{}}
\toprule
\textbf{Benchmark} & \textbf{Total} & \textbf{Multimodal} & \textbf{Text-Only} \\
\midrule
ErrorRadar & 2,376 & 2,376 & 0 \\
DrawEduMath & 2,030 & 2,030 & 0 \\
ScratchMath & 1,720 & 1,720 & 0 \\
\newbench & 1,419 & 1,419 & 0 \\
StepVerify & 1,002 & 0 & 1,002 \\
TutorBench & 171 & 111 & 60 \\
\midrule
\textbf{Total} & \textbf{8,718} & \textbf{7,656} & \textbf{1,062} \\
\bottomrule
\end{tabular}
\endgroup
\vspace{-8pt}
\end{wraptable}
\begingroup
\parfillskip=0pt plus 0.24\linewidth
To comprehensively test diagnostic generalization across languages, input modalities, educational stages, and problem formats, we evaluate every model across six mathematical error-diagnosis benchmarks totaling 8,718 problems (Table~\ref{tab:eval-datasets}).
Specifically, this suite spans 7,656 multimodal items pairing problem figures or handwritten student work with text alongside 1,062 text-only items.
ErrorRadar (2,376), DrawEduMath (2,030), and ScratchMath (1,720) test visual grounding on K--12 diagrams and handwritten scratchpads, while \newbench (1,419) adds real-world Chinese K--12 multimodal student mistakes spanning 37 fine-grained error categories with paired problem figures and handwritten work.
StepVerify (1,002) probes text-based stepwise verification, and TutorBench (171) extends coverage to college-level calculus and statistics across both text and multimodal tutoring.
All images are standardized to orientation-corrected RGB PNGs at original resolution for consistent generation and evaluation.

For each item, the evaluated model receives the problem statement, any available student answer, written steps, and image under a unified prompt.
It first judges whether a diagnosable error exists and then outputs a structured JSON explanation covering the error cause, solution, final answer, and verification check.

To reduce single-judge bias, every explanation is scored independently by two LLM judges, DeepSeek-V4.1-Flash and GLM-5.3-Flash, using our \precdu evaluation rubric (Appendix~\ref{app:eval-prompts}).
Before scoring, we precompute a shared, model-agnostic mathematical verification of each problem to serve as a consistent factual reference for the judges, while extracting only the student-facing explanation text from each model response.
Figure~\ref{fig:overview-leaderboard} displays top-6 rankings separately under each judge, Table~\ref{tab:precdu-leaderboard} averages both judges across all six benchmarks, and overall scores reflect exact sample-level means across all 8,718 problems.
\par
\endgroup

\subsubsection{Overall Performance}
\begin{table}[t]
\centering
\caption{Overall PRECDU scores across 18 models on six mathematical error-diagnosis benchmarks (0--100 scale, \(n = 8{,}718\), dual-judge mean), with best scores per column in \sqbest{bold} and second-best \sqsecond{underlined}.}
\label{tab:precdu-leaderboard}
\vspace{2pt}
\begingroup
\footnotesize
\setlength{\tabcolsep}{4.0pt}
\renewcommand{\arraystretch}{1.15}
\resizebox{\linewidth}{!}{%
\begin{tabular}{@{}l>{\columncolor{SQPurpleTint}}ccccccc@{}}
\toprule
 & \cellcolor{SQPurpleTint} & \multicolumn{6}{c}{\cellcolor{SQBlueTint}\textbf{Individual Benchmarks}} \\
\cmidrule(l){3-8}
\textbf{Model} & \textbf{Overall} & \textbf{\newbench} & \textbf{ErrorRadar} & \textbf{DrawEduMath} & \textbf{ScratchMath} & \textbf{StepVerify} & \textbf{TutorBench} \\
\midrule
\multicolumn{8}{@{}l}{\textit{\textcolor{SQMuted}{Proprietary \& Frontier Models}}} \\
Claude-Fable-5.1 & \sqbest{73.5} & \sqsecond{80.9} & \sqbest{79.2} & \sqsecond{54.9} & \sqbest{75.0} & \sqbest{84.0} & \sqbest{78.2} \\
GPT-6-Astra & 71.9 & 80.4 & 77.6 & 53.5 & \sqsecond{74.7} & \sqsecond{78.7} & 73.5 \\
Gemini-4-Argon & 70.4 & 78.0 & 77.3 & 52.4 & 71.3 & 77.7 & 73.7 \\
Kimi-K3 & 66.3 & 76.0 & 71.5 & 47.5 & 67.8 & 75.1 & 71.8 \\
GLM-5.3-Flash & 64.7 & 71.6 & 70.4 & 49.3 & 65.4 & 70.3 & 69.5 \\
Grok-4.7 & 62.3 & 70.3 & 67.3 & 42.1 & 65.7 & 73.0 & 69.8 \\
DeepSeek-V4.1-Flash & 57.0 & 63.9 & 61.5 & 42.7 & 56.1 & 65.4 & 59.5 \\
\midrule
\multicolumn{8}{@{}l}{\textit{\textcolor{SQMuted}{Open-Source Models}}} \\
Omni-Edu-27B & 50.8 & 57.3 & 58.0 & 34.4 & 52.4 & 55.2 & 46.4 \\
Qwen3.8-27B & 50.4 & 58.0 & 58.2 & 29.1 & 53.9 & 57.7 & 50.6 \\
Qwen3.5-9B & 49.0 & 52.9 & 55.1 & 34.8 & 48.9 & 57.3 & 52.9 \\
GLM-4.1V-9B-Thinking & 48.4 & 56.1 & 52.6 & 27.0 & 54.0 & 63.2 & 40.5 \\
Qwen3.5-9B-Base & 47.3 & 50.8 & 52.6 & 36.3 & 47.1 & 51.7 & 49.8 \\
Omni-Edu-9B & 45.4 & 47.3 & 51.5 & 37.8 & 46.1 & 43.5 & 39.9 \\
InternVL3\_5-8B & 39.8 & 44.2 & 40.6 & 32.7 & 42.8 & 40.7 & 39.1 \\
Ministral-3-14B-Reasoning-2512 & 38.9 & 45.3 & 38.1 & 26.7 & 42.6 & 51.6 & 36.8 \\
MiniCPM-V-4\_5 & 36.7 & 40.1 & 34.9 & 34.5 & 38.9 & 38.2 & 32.7 \\
Llama-3.2-11B-Vision-Instruct & 23.7 & 24.1 & 26.1 & 18.1 & 25.2 & 24.7 & 20.8 \\
\midrule
\multicolumn{8}{@{}l}{\textit{\textcolor{SQMuted}{Our Model}}} \\
\rowcolor{SQBlueTint}
\textbf{\ourmodel} & \sqsecond{72.8} & \sqbest{81.1} & \sqsecond{78.5} & \sqbest{63.0} & 69.6 & 73.1 & \sqsecond{74.2} \\
\bottomrule
\end{tabular}%
}
\endgroup
\end{table}

\begingroup
\parfillskip=0pt plus 0.24\linewidth
Figure~\ref{fig:overview-leaderboard} and Table~\ref{tab:precdu-leaderboard} summarize diagnostic performance across all evaluated models on the 8,718-problem suite.
Overall scores span nearly 50 points, separating models cleanly into three capability tiers: leading proprietary systems in the low 70s, mid-tier proprietary models from the high 50s to mid-60s, and open-source baselines hovering at or below 50.
Even the strongest general-purpose frontier models stay well below the 100-point ceiling, leaving substantial headroom for pedagogically grounded mathematics error diagnosis.
Meanwhile, the 22.7-point gap between the prior highest-scoring open-source baseline and the leading proprietary model confirms that strong general problem solving alone rarely translates into high-value diagnostic feedback for struggling students.

Comparing performance across the six benchmarks reveals a clear shift in difficulty across diagnostic settings.
Frontier models perform relatively strongly on text-based stepwise verification in StepVerify, structured problem diagrams in ErrorRadar, and curated K--12 items in \newbench, where visual ambiguity is more controlled.
Once diagnosis requires jointly interpreting messy handwritten student work and visual diagrams in DrawEduMath, however, scores drop sharply across the board, with the exception of \ourmodel, with even the strongest proprietary baselines falling into the low-to-mid 50s and open-source models trailing far behind.
This cross-benchmark drop indicates that text-level reasoning strength does not carry over reliably to authentic handwritten error diagnosis, where visual evidence grounding and targeted scaffolding remain key bottlenecks in authentic real-world classroom mathematics tutoring scenarios.

Within this landscape, \ourmodel breaks decisively past the open-source ceiling to lead the frontier tier.
Under the GLM-5.3-Flash judge (Figure~\ref{fig:overview-leaderboard}(a)), \ourmodel takes first place overall at 77.9, outperforming the strongest open-source baseline by 23.7 points and surpassing every proprietary system including Claude-Fable-5.1, GPT-6-Astra, and Gemini-4-Argon.
Notably, it sweeps first place across all four featured views under GLM-5.3-Flash, leading DrawEduMath by 8.9 points at 68.8 while also topping \newbench at 85.0 and ErrorRadar at 83.4.
Under the stricter DeepSeek-V4.1-Flash judge (Figure~\ref{fig:overview-leaderboard}(b)), \ourmodel ranks second overall at 67.7, exceeding the top open-source baseline by 20.4 points and outperforming both GPT-6-Astra and Gemini-4-Argon while retaining first place on both DrawEduMath at 57.3 (a 7.4-point margin) and \newbench at 77.2.
Across the remaining benchmarks in Table~\ref{tab:precdu-leaderboard}, \ourmodel also places second on TutorBench and remains closely competitive on ScratchMath and StepVerify.
Taken together, these per-judge results show that aligning a model directly around diagnostic evidence and instructional value enables it to rival or surpass leading frontier systems overall and pull clearly ahead on demanding real-world handwritten multimodal diagnosis.

\begin{figure}[t]
  \centering
  \includegraphics[width=\linewidth]{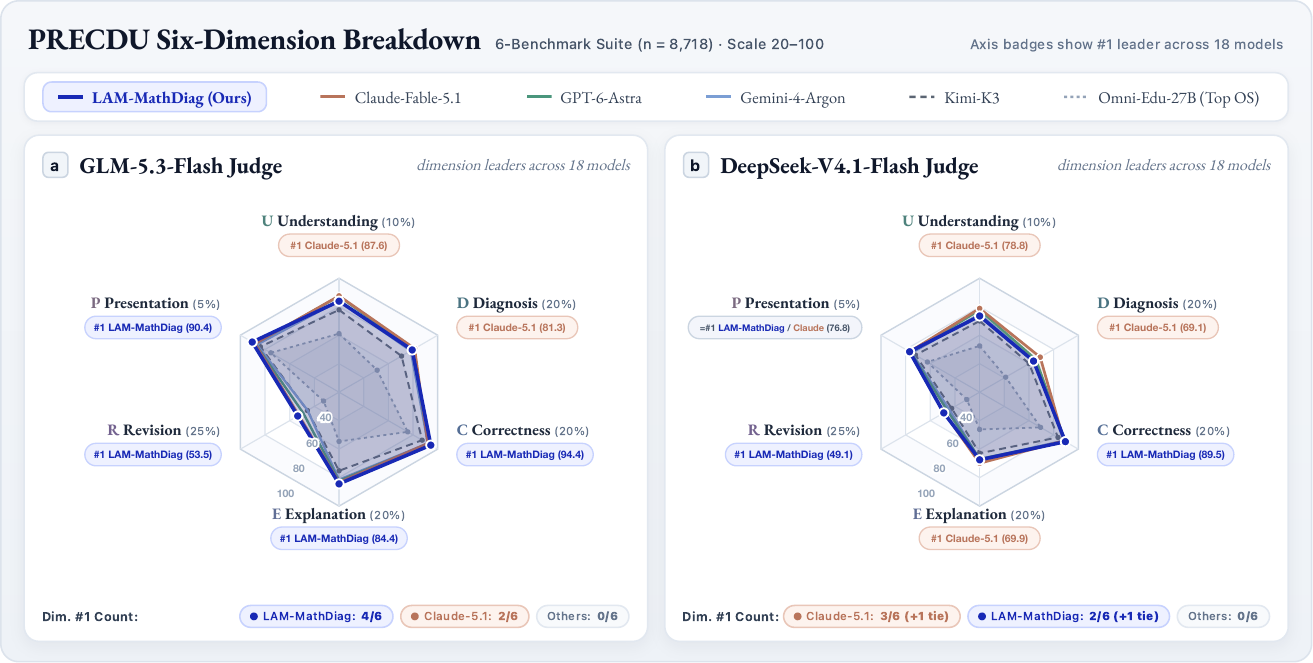}
  \caption{Fine-grained PRECDU six-dimension breakdown on the 8,718-problem suite (0--100 scale, rings 40--100) under \textbf{(a)}~GLM-5.3-Flash and \textbf{(b)}~DeepSeek-V4.1-Flash judges. Axes follow \(\text{U} \to \text{D} \to \text{C} \to \text{E} \to \text{R} \to \text{P}\), with badges noting each dimension's leader across all 18 models and per-judge summary leader counts below.}
  \label{fig:precdu-radar}
\end{figure}

Decomposing the composite leaderboard into the six \precdu dimensions (Figure~\ref{fig:precdu-radar}) clarifies where current models excel and where instructional bottlenecks persist.
Across all 18 systems and both judges, scores peak on mathematical Correctness (\subtag{PRECDUC}{C}, reaching 94.4 under GLM-5.3-Flash and 89.5 under DeepSeek-V4.1-Flash) and Presentation (\subtag{PRECDUP}{P}), remain solid on Understanding (\subtag{PRECDUU}{U}), Diagnosis (\subtag{PRECDUD}{D}), and Explanation (\subtag{PRECDUE}{E}) among frontier models, yet contract sharply on Revision (\subtag{PRECDUR}{R}), where even leading proprietary systems fall to 45.5--53.5 under GLM-5.3-Flash and 44.5--49.1 under DeepSeek-V4.1-Flash while open-source baselines remain in the low 30s.
This shared indentation confirms that verifying the student's original error and providing transferable prevention guidance remain the primary gap separating mathematical problem solving from effective tutoring.
Examining per-dimension leaders across all 18 models further reveals that first-place finishes concentrate exclusively in two systems, with \ourmodel and Claude-Fable-5.1 claiming every dimension across both judges while all other proprietary and open-source baselines record zero dimension leads.
Specifically, \ourmodel leads four of the six dimensions under GLM-5.3-Flash (\subtag{PRECDUC}{C} at 94.4, \subtag{PRECDUE}{E} at 84.4, \subtag{PRECDUR}{R} at 53.5, and \subtag{PRECDUP}{P} at 90.4), whereas Claude-Fable-5.1 leads \subtag{PRECDUU}{U} (87.6) and \subtag{PRECDUD}{D} (81.3).
Under the stricter DeepSeek-V4.1-Flash judge, \ourmodel retains first place on both \subtag{PRECDUC}{C} (89.5) and the highest-weighted \subtag{PRECDUR}{R} dimension (49.1) while tying for first on \subtag{PRECDUP}{P} (76.8), pointing directly to stronger mathematical rigor and actionable revision guidance across the suite.
\par
\endgroup

\subsubsection{Human Consistency Alignment}
\begingroup
\parfillskip=0pt plus 0.24\linewidth
To validate the operational clarity of \precdu alongside the reliability of our dual-judge pipeline, we conducted a stratified human audit spanning 15 evaluated models across 41 fine-grained mathematical error categories, totaling 1,230 paired items and 2,460 independent human--judge reviews drawn from these public benchmarks.
Human experts approved over 95\% of automated ratings from both judges, reaching 96.1\% for DeepSeek-V4.1-Flash and 95.2\% for GLM-5.3-Flash.
On identical items, 94.0\% of evaluations were jointly approved by both judges, 97.3\% received approval from at least one judge, and only 2.7\% were disapproved by both.
This reliability holds broadly across the full error taxonomy, with the vast majority of categories exceeding 90\% approval under both judges, and becomes sharpest on well-structured, evidence-grounded explanations such as \ourmodel, which attains 97.6\% joint human approval alongside 100.0\% inter-judge audit agreement (Figure~\ref{fig:human-alignment}(b)).

\begin{figure}[t]
  \centering
  \includegraphics[width=\linewidth]{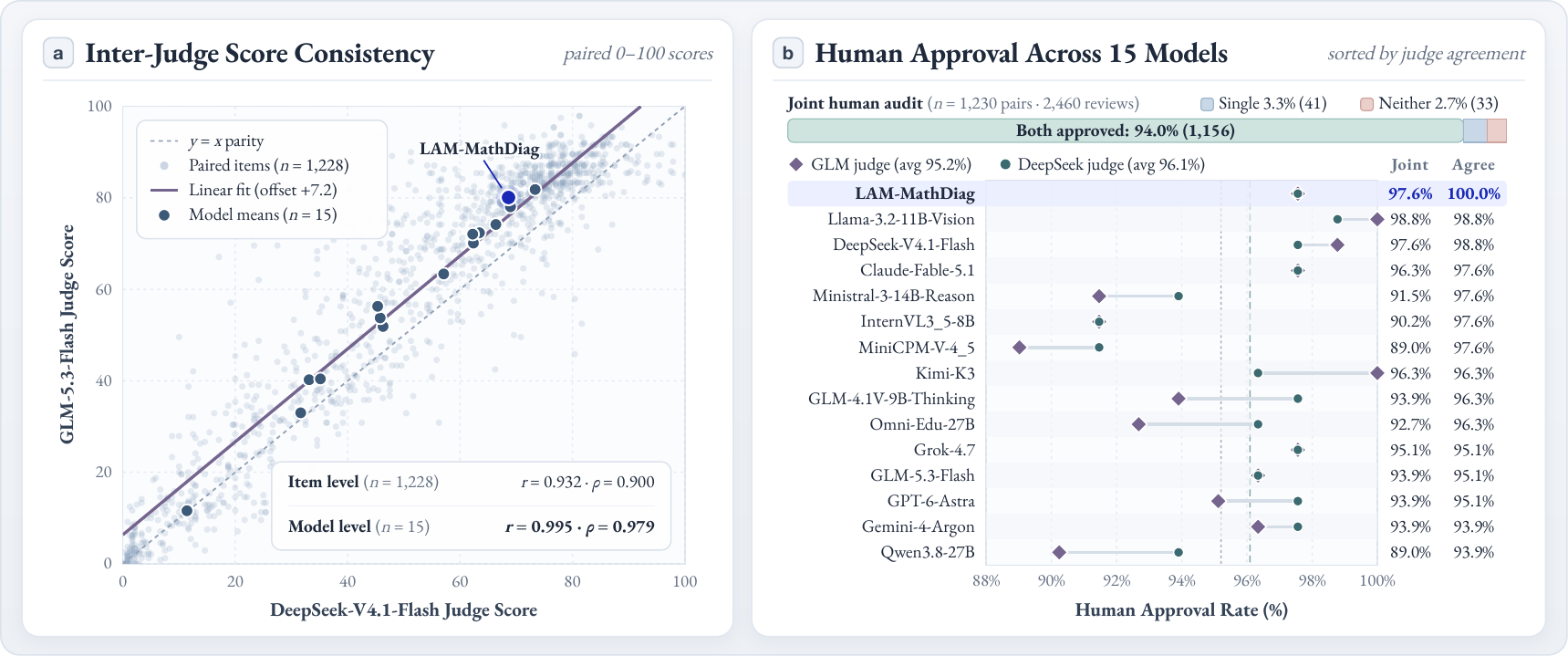}
  \caption{Human consistency alignment across 1,230 paired items (2,460 human--judge reviews). \textbf{(a)}~Paired DeepSeek-V4.1-Flash and GLM-5.3-Flash scores (light dots), 15 model means (dark dots), parity line, and linear fit. \textbf{(b)}~Joint audit breakdown (top) and per-model human approval rates under GLM-5.3-Flash (diamonds) and DeepSeek-V4.1-Flash (dots). \emph{Joint} denotes the share of items approved for both judges, and \emph{Agree} denotes the share on which the human verdicts for the two judges coincide; rows are ordered by \emph{Agree}.}
  \label{fig:human-alignment}
\end{figure}

Figure~\ref{fig:human-alignment}(a) further examines score alignment between the two independent judge families, showing strong agreement at both the item level (\(r = 0.932\), \(\rho = 0.900\)) and the model-mean level (\(r = 0.995\), \(\rho = 0.979\)).
While GLM-5.3-Flash scores systematically higher than DeepSeek-V4.1-Flash by an average of 7.2 points, their near-identical ranking confirms that \precdu locks in consistent cross-family orderings and that averaging both judges smooths single-judge calibration leniency.
Across all 15 models in Figure~\ref{fig:human-alignment}(b), human approval stays tightly concentrated between 89\% and 100\% regardless of model tier, spanning leading proprietary systems, weak open-source baselines, and self-judging pairs with no sign of self-preference.
This cross-model stability directly confirms that the frontier-tier standing of \ourmodel in Table~\ref{tab:precdu-leaderboard} reflects genuine, human-verified diagnostic quality without judge bias.
By benchmark, human approval consistently exceeds 92\% across StepVerify, ScratchMath, ErrorRadar, and TutorBench, while the small 2.7\% joint-disapproval slice concentrates in DrawEduMath, where messy handwritten steps and dense diagram labels make authentic classroom diagnosis hardest even for frontier multimodal judges and further underscore the significance of \ourmodel's 8.1-point lead.
\par
\endgroup

\section{Methodology}
\label{sec:training-pipeline}

\subsection{Method Overview}
\label{subsec:pipeline-overview}

\begingroup
\parfillskip=0pt plus 0.24\linewidth
Transforming a general-purpose vision-language backbone \(\theta_0\)---specifically Qwen3.8-27B, a dense vision-language model with 27B language parameters---into a reliable mathematical error diagnostician requires aligning structural grounding, fine-grained \precdu pedagogical rubrics, and frontier data coverage without test-time tool overhead. Given multimodal student input \(x = (q, s, I, \rho)\), our post-training pipeline optimizes a standalone policy \(\pi_\theta(z, y \mid x)\) that deliberates over latent trace \(z\) before emitting a grounded five-field diagnostic object \(y\). Training proceeds across three coupled components: Stage~1 (\emph{Evidence-First SFT}; Section~\ref{subsec:evidence-sft}) establishes fact-anchored five-field grounding while preserving visual perception and native \texttt{<think>} capability; Stage~2 (\emph{HG-PRECDU-GRPO}; Section~\ref{subsec:hg-precdu-grpo}) optimizes multi-dimensional pedagogical criteria through an anti-hallucination evidence-gated advantage circuit; and an outer \emph{Harness-in-the-Loop Data RSI} engine (Section~\ref{subsec:harness-rsi}) recursively converts residual failure modes into symbol-verified traces and paired frontier variants distilled back into policy weights.
\par
\endgroup

\subsection{Evidence-First Supervised Fine-Tuning}
\label{subsec:evidence-sft}

\begin{figure}[t]
  \centering
  \includegraphics[width=\linewidth]{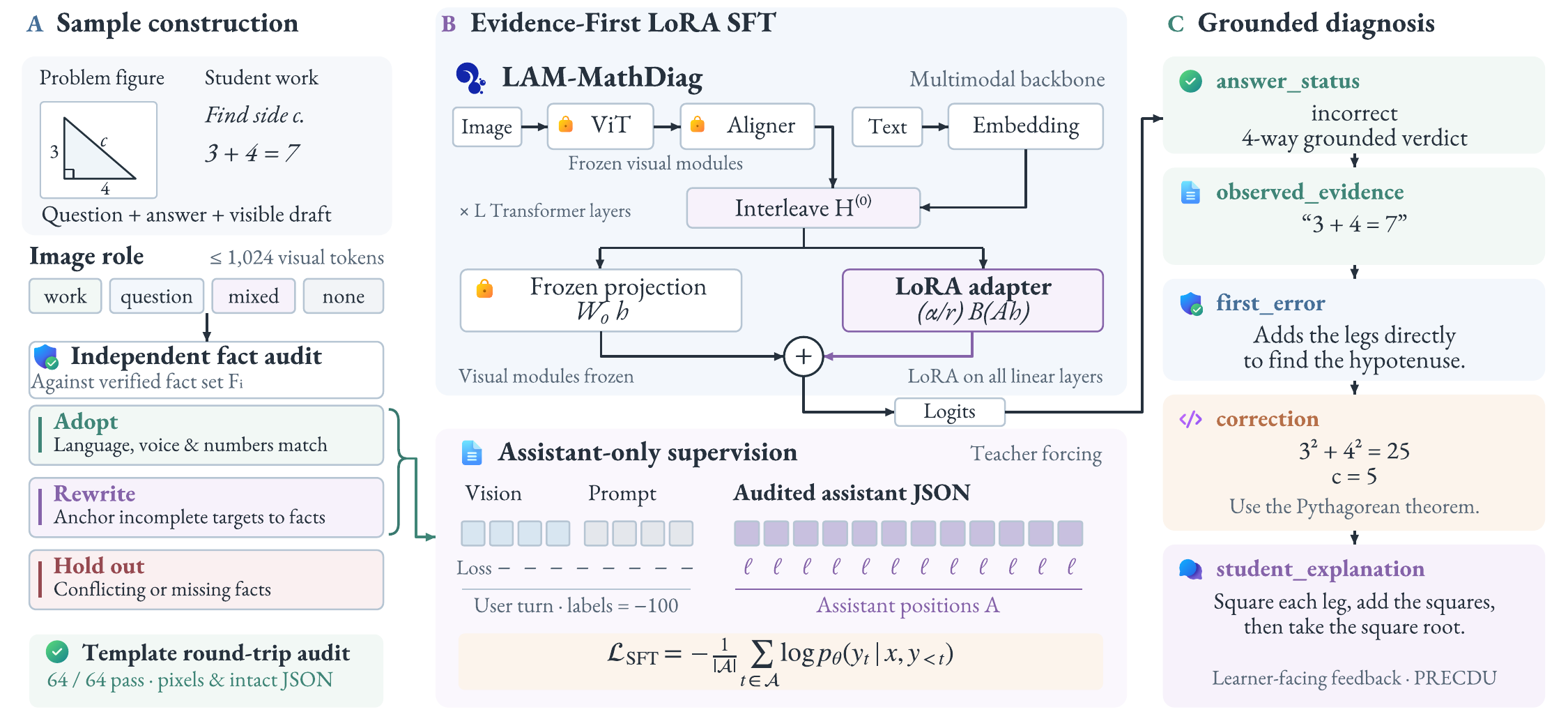}
  \caption{Overview of Stage~1 Evidence-First LoRA SFT. \textbf{(a)} Sample construction pairs multimodal inputs and image roles (\(N_v \le 1{,}024\) visual tokens) with an independent three-way fact audit (\emph{Adopt}, \emph{Rewrite}, \emph{Hold out}) and 64 stratified template round-trip checks. \textbf{(b)} Vision encoder and aligner remain frozen while LoRA adapters update all linear layers of \ourmodel under assistant-only teacher forcing. \textbf{(c)} Grounded five-field diagnostic JSON schema.}
  \label{fig:evidence-sft}
\end{figure}

\begingroup
\parfillskip=0pt plus 0.24\linewidth
Directly modeling free-form explanations \(p_\theta(f \mid q, s)\) in mathematical error diagnosis encourages models to solve problems independently and speculate about unshown student steps, undermining factual grounding in \subtag{PRECDUU}{U} and step localization in \subtag{PRECDUD}{D}, whereas aggressive full-parameter fine-tuning risks degrading fine-grained visual recognition of handwritten work. Stage~1 resolves this trade-off through \emph{Evidence-First Supervised Fine-Tuning} (Figure~\ref{fig:evidence-sft}), combining audited multimodal sample construction (Figure~\ref{fig:evidence-sft}a), vision-frozen low-rank adaptation under assistant-only supervision (Figure~\ref{fig:evidence-sft}b), and a grounded five-field diagnostic schema (Figure~\ref{fig:evidence-sft}c).

Each multimodal instance is represented as \(x = (q, s, I, \rho)\), pairing problem statement \(q\), student text \(s\), optional image \(I\) (\(N_v \le 1{,}024\) visual tokens), and explicit image role \(\rho \in \{\texttt{work}, \texttt{question}, \texttt{mixed}, \texttt{none}\}\) to disambiguate printed conditions from student scratchwork (Figure~\ref{fig:evidence-sft}a). Given an independently verified fact set \(\mathcal{F}_i\), an audit operator \(\Psi\) partitions raw candidates \((x_i, \tilde{y}_i) \in \mathcal{D}_{\text{raw}}\) into three disjoint outcomes:
\begin{equation}
  \label{eq:sft-audit}
  \Psi(x_i, \tilde{y}_i, \mathcal{F}_i) =
  \begin{cases}
    (x_i, \tilde{y}_i) \in \mathcal{D}_{\text{adopt}}, & \text{if language, voice, and numbers match } \mathcal{F}_i, \\[3pt]
    (x_i, \mathcal{R}(x_i, \mathcal{F}_i)) \in \mathcal{D}_{\text{rewrite}}, & \text{if } \mathcal{F}_i \text{ holds, } \tilde{y}_i \text{ incomplete}, \\[3pt]
    \varnothing \; (\text{to } \mathcal{D}_{\text{holdout}}), & \text{if } \mathcal{F}_i \text{ conflicts or is missing},
  \end{cases}
\end{equation}
where \(\mathcal{R}(x_i, \mathcal{F}_i)\) reconstructs fact-anchored targets so that \(\mathcal{D}_{\text{SFT}} = \mathcal{D}_{\text{adopt}} \cup \mathcal{D}_{\text{rewrite}}\) covers all valid student states while excluding ill-posed items, verified by 64 stratified template round-trip checks.

On the Qwen3.8-27B multimodal backbone \(\theta = (\theta_{\text{vit}}, \theta_{\text{align}}, \theta_{\text{llm}})\) of \ourmodel (Figure~\ref{fig:evidence-sft}b, top), the frozen \(\mathrm{ViT}_{\theta_{\text{vit}}}\) and \(\mathrm{Aligner}_{\theta_{\text{align}}}\) interleave visual features with text embeddings \(\mathrm{Embed}(q, s, \rho)\) into the input sequence \(H^{(0)}\). Both visual modules remain frozen (\(\nabla_{\theta_{\text{vit}}} \equiv 0, \nabla_{\theta_{\text{align}}} \equiv 0\)) to preserve handwriting perception, while low-rank adapters \(\phi = \{A_\ell, B_\ell\}_{\ell=1}^{|\mathcal{L}_{\text{linear}}|}\) attach to all linear projections across the \(L\) Transformer layers:
\begin{equation}
  \label{eq:sft-lora}
  H^{(0)} = \mathrm{Interleave}\!\Big(\mathrm{Aligner}_{\theta_{\text{align}}}\!\big(\mathrm{ViT}_{\theta_{\text{vit}}}(I)\big),\; \mathrm{Embed}(q, s, \rho)\Big), \qquad
  h' = W_0 h + \frac{\alpha}{r}\, B(Ah),
\end{equation}
with \(A \in \mathbb{R}^{r \times d_{\text{in}}}\), \(B \in \mathbb{R}^{d_{\text{out}} \times r}\), and \(r \ll \min(d_{\text{in}}, d_{\text{out}})\).

At the output interface (Figure~\ref{fig:evidence-sft}c), the model emits an ordered five-field JSON object \(y = (y_{\text{st}}, y_{\text{ev}}, y_{\text{err}}, y_{\text{cor}}, y_{\text{exp}})\) covering \texttt{answer\_status}, \texttt{observed\_evidence}, \texttt{first\_error}, \texttt{correction}, and \texttt{student\_explanation}. Under causal masking, this topological order enforces an evidence-first factorization:
\begin{equation}
  \label{eq:sft-factorization}
  p_{\theta}(y \mid x)
  = p_{\theta}(y_{\text{st}}, y_{\text{ev}} \mid x)\,
    p_{\theta}(y_{\text{err}} \mid x, y_{\text{st}}, y_{\text{ev}})\,
    p_{\theta}(y_{\text{cor}} \mid x, y_{\le \text{err}})\,
    p_{\theta}(y_{\text{exp}} \mid x, y_{\le \text{cor}}),
\end{equation}
committing the policy to visible student work (\subtag{PRECDUU}{U}) before localizing errors (\subtag{PRECDUD}{D}), deriving verified remedies (\subtag{PRECDUC}{C}), and synthesizing learner-facing feedback (\subtag{PRECDUE}{E}, \subtag{PRECDUR}{R}, \subtag{PRECDUP}{P}). Masking vision and prompt positions via ignore labels (\(\tilde{y}_t = -100,\; \forall t \notin A\); Figure~\ref{fig:evidence-sft}b, bottom), we minimize the assistant-only negative log-likelihood over audited JSON positions \(A\):
\begin{equation}
  \label{eq:sft-loss}
  \mathcal{L}_{\text{SFT}}(\phi)
  = \mathbb{E}_{(x, y) \sim \mathcal{D}_{\text{SFT}}}\!\left[
    -\,\frac{1}{|A|} \sum_{t \in \mathcal{A}_y} \log p_{\theta(\phi)}\!\left(y_t \mid x, y_{<t}\right)
  \right], \qquad \mathcal{A}_y \equiv A.
\end{equation}
Because Eq.~\eqref{eq:sft-lora} minimally perturbs the pretrained representation manifold, the resulting policy \(\pi_{\text{SFT}} \triangleq p_{\theta(\phi^\star)}\) preserves native test-time deliberation over latent reasoning traces \(z \in \mathcal{Z}\):
\begin{equation}
  \label{eq:sft-think}
  \pi_{\text{SFT}}^{\text{think}}(y \mid x)
  = \sum_{z \in \mathcal{Z}} \pi_{\text{SFT}}(z \mid x)\, \pi_{\text{SFT}}(y \mid x, z).
\end{equation}
While Eq.~\eqref{eq:sft-loss} establishes structural fidelity and grounded localization, uniform token-level supervision lacks sequence-level credit assignment for error verification (\subtag{PRECDUR}{R2}), transferable prevention rules (\subtag{PRECDUR}{R3}), and concise latent reasoning; thus \(\pi_{\text{SFT}}\) initializes both the actor and reference policy \(\pi_{\text{ref}}\) for Stage~2 reinforcement learning.
\par
\endgroup

\subsection{Hierarchical Gated Reinforcement Learning}
\label{subsec:hg-precdu-grpo}

\begin{figure}[t]
  \centering
  \includegraphics[width=\linewidth]{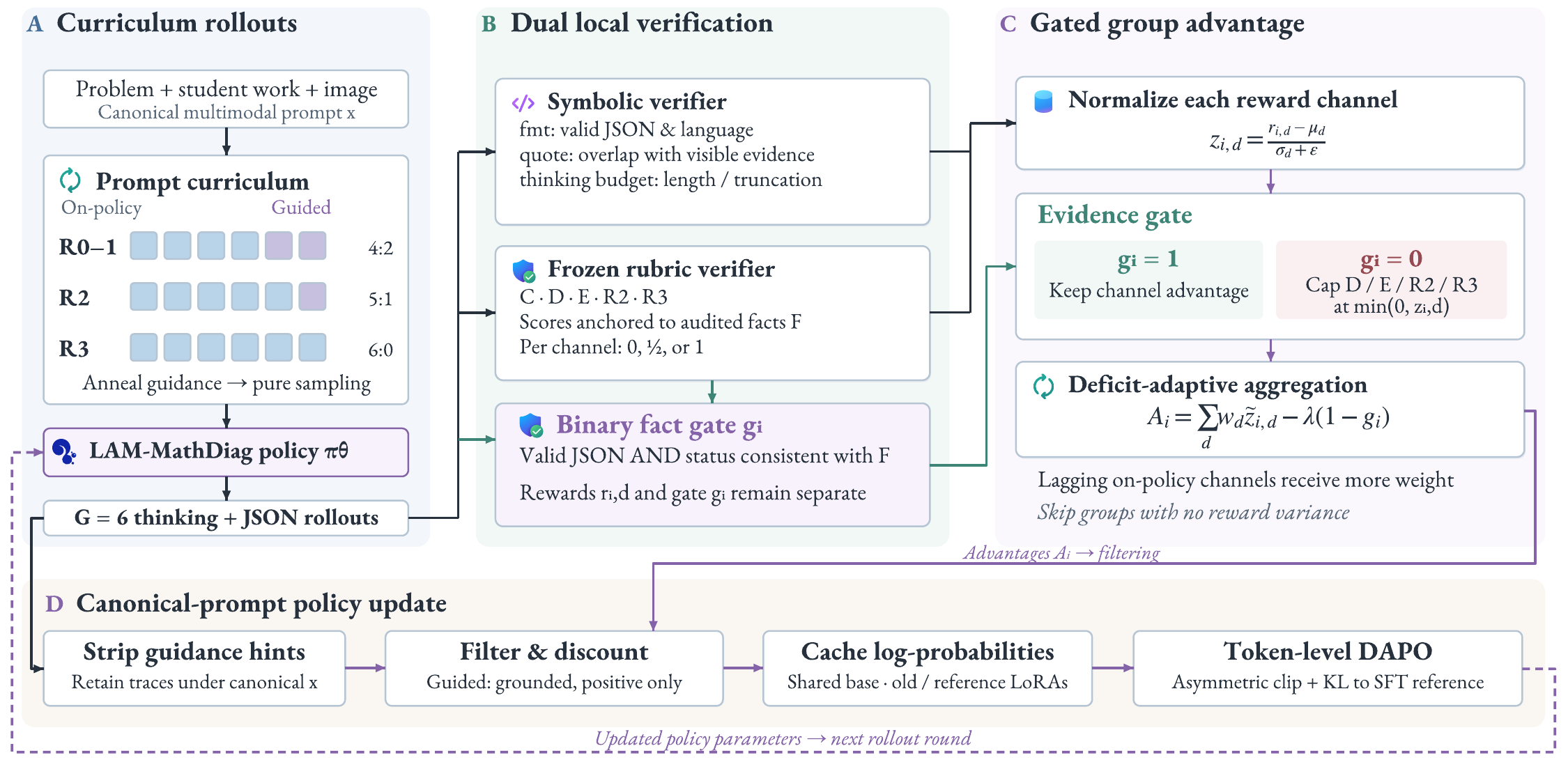}
  \caption{Overview of Stage~2 HG-PRECDU-GRPO. \textbf{(a)} Curriculum prompt mixture schedules 6 thinking rollouts per problem across four rounds (\texttt{R0--1}, \texttt{R2}, \texttt{R3}) to anneal guided scaffolds into pure on-policy sampling. \textbf{(b)} Dual local verification combines deterministic symbolic checks (\texttt{fmt}, \texttt{quote}, thinking budget) with a frozen rubric verifier (\texttt{C}, \texttt{D}, \texttt{E}, \texttt{R2}, \texttt{R3}) and binary fact gate \(g\). \textbf{(c)} Decoupled advantage circuit normalizes each channel across group rollouts, caps ungrounded pedagogical advantages via an evidence gate, and weights channels by on-policy deficits. \textbf{(d)} Hint stripping, dual-LoRA log-probability caching, and asymmetric token-level DAPO policy updates.}
  \label{fig:hg-precdu-grpo}
\end{figure}

\begingroup
\parfillskip=0pt plus 0.24\linewidth
Scalar-reward RL struggles on diagnostic tutoring: high-order revisions (\subtag{PRECDUR}{R2}, \subtag{PRECDUR}{R3}) rarely emerge under naive exploration, linear reward aggregation invites ungrounded rhetoric, and unconstrained \texttt{<think>} traces drift into truncation. Stage~2 introduces \emph{HG-PRECDU-GRPO} (Figure~\ref{fig:hg-precdu-grpo}) to resolve all three bottlenecks via curriculum rollouts, dual verification, an evidence-gated advantage circuit, and asymmetric token-level policy optimization.

Initialized at \(\pi_{\theta^{(0)}} = \pi_{\text{SFT}}\), round \(k \in \{0,1,2,3\}\) samples \(G = 6\) trajectories \(\tau_i = (z_i, y_i)\) per problem \(x\) from a scheduled prompt mixture (Figure~\ref{fig:hg-precdu-grpo}a) that anneals guided scaffolds \(x^{\text{hint}}\) into pure on-policy sampling via \((n_0, n_1, n_2, n_3) = (4, 4, 5, 6)\):
\begin{equation}
  \label{eq:rl-rollout}
  \tau_i \sim \pi_{\theta^{(k)}}\!\big(\cdot \mid x^{(i)}\big), \qquad
  x^{(i)} =
  \begin{cases}
    x \quad (\text{mode } m_i = \text{on}), & 1 \le i \le n_k, \\
    x^{\text{hint}} \quad (\text{mode } m_i = \text{guide}), & n_k < i \le G.
  \end{cases}
\end{equation}
Local verification (Figure~\ref{fig:hg-precdu-grpo}b) scores seven channels \(\mathcal{C} = \{\texttt{fmt}, \texttt{quote}, \texttt{C}, \texttt{D}, \texttt{E}, \texttt{R2}, \texttt{R3}\}\) without external APIs. The symbolic verifier computes quote overlap \(r_{i,\texttt{quote}} \in [0,1]\) (\subtag{PRECDUU}{U3}) and format-budget reward \(r_{i,\texttt{fmt}}\) with piecewise length control \(b(z_i)\) (\subtag{PRECDUP}{P}):
\begin{equation}
  \label{eq:rl-symbolic}
  r_{i,\texttt{fmt}} = \alpha_{1}\mathbb{I}_{\text{json}} + \alpha_{2}\mathbb{I}_{\text{lang}} + \alpha_{3} b(z_i), \;\;
  b(z_i) =
  \begin{cases}
    1, & |z_i| \in [L_{\min}, L_{\max}], \\
    0, & \text{truncated}, \\
    \max(b_{\min}, 1 - \tfrac{|z_i| - L_{\max}}{\Delta L}), & |z_i| > L_{\max}.
  \end{cases}
\end{equation}
In parallel, a frozen rubric verifier anchored to audit facts \(\mathcal{F}\) evaluates \(r_{i,d} \in \{0, \tfrac{1}{2}, 1\}\) for \(d \in \{\texttt{C}, \texttt{D}, \texttt{E}, \texttt{R2}, \texttt{R3}\}\) and emits the binary fact gate:
\begin{equation}
  \label{eq:rl-gate}
  g_i = \mathbb{I}\!\big[\mathbb{I}_{\text{json}}(y_i) = 1 \;\wedge\; \mathrm{StatusConsistent}(y_{i,\text{st}}, \mathcal{F})\big] \in \{0, 1\}.
\end{equation}

In the decoupled advantage circuit (Figure~\ref{fig:hg-precdu-grpo}c), each channel is standardized within the \(G\)-rollout group \((\mu_d, \sigma_d)\), while pedagogical channels \(\mathcal{C}_{\text{ped}} = \{\texttt{D}, \texttt{E}, \texttt{R2}, \texttt{R3}\}\) pass through an evidence gate that blocks positive credit whenever \(g_i = 0\):
\begin{equation}
  \label{eq:rl-zgate}
  z_{i,d} = \frac{r_{i,d} - \mu_d}{\sigma_d + \epsilon}, \qquad
  \tilde{z}_{i,d} = g_i z_{i,d} + (1 - g_i)\!\left[\mathbb{I}(d \notin \mathcal{C}_{\text{ped}})\, z_{i,d} + \mathbb{I}(d \in \mathcal{C}_{\text{ped}})\min(0, z_{i,d})\right].
\end{equation}
Groups with \(\max_{d \in \mathcal{C}} \sigma_d \le \epsilon\) are skipped. On-policy channel means \(\bar{r}_d^{(k)}\) drive deficit-adaptive weights \(w_d^{(k)}\) to focus gradients on lagging \subtag{PRECDUR}{R2}/\subtag{PRECDUR}{R3} skills, yielding the gated group advantage \(A_i\):
\begin{equation}
  \label{eq:rl-weights}
  w_d^{(k)} = \frac{w_{d,0}\big(1 - \bar{r}_d^{(k)} + \delta\big)^\gamma}{\sum_{d' \in \mathcal{C}} w_{d',0}\big(1 - \bar{r}_{d'}^{(k)} + \delta\big)^\gamma}, \qquad
  A_i = \sum_{d \in \mathcal{C}} w_d^{(k)} \tilde{z}_{i,d} - \lambda (1 - g_i).
\end{equation}

Prior to optimization (Figure~\ref{fig:hg-precdu-grpo}d), hints are stripped so every retained trajectory is evaluated under canonical prompt \(x\), with selective positive-only filtering and discounting (\(\eta_{\text{guide}} < 1\)) on guided rollouts:
\begin{equation}
  \label{eq:rl-filter}
  \hat{A}_i =
  \begin{cases}
    \mathrm{clip}(A_i, -A_{\max}, A_{\max}), & m_i = \text{on} \;\wedge\; |A_i| \ge \tau_0, \\
    \min(\eta_{\text{guide}} A_i, A_{\text{guide}}), & m_i = \text{guide} \;\wedge\; g_i = 1 \;\wedge\; A_i > \tau_{+}, \\
    0 \;\; (\text{discarded}), & \text{otherwise}.
  \end{cases}
\end{equation}
Caching log-probabilities from behavior policy \(\pi_{\text{old}} = \pi_{\theta^{(k)}}\) and frozen reference \(\pi_{\text{ref}} = \pi_{\text{SFT}}\) on a shared base with dual LoRAs, we minimize the token-level asymmetric DAPO objective over response mask \(\mathcal{T}_i\) (\texttt{<think>} plus five-field JSON):
\begin{equation}
  \label{eq:rl-dapo}
  \mathcal{L}_{\text{RL}}(\theta)
  = \mathbb{E}_{(x, \tau_i)}\!\left[
    \frac{1}{|\mathcal{T}_i|} \!\sum_{t \in \mathcal{T}_i}\! \Big(
      \!-\!\min\!\big\{\rho_{i,t} \hat{A}_i,\, \mathrm{clip}_{[1-\varepsilon_{-},\, 1+\varepsilon_{+}]}(\rho_{i,t}) \hat{A}_i\big\}
      + \beta \big(e^{u_{i,t}} - u_{i,t} - 1\big)
    \Big)
  \right],
\end{equation}
with importance ratio and Schulman unbiased KL divergence defined under canonical prompt \(x\) as
\begin{equation}
  \label{eq:rl-ratios}
  \rho_{i,t} = \frac{\pi_\theta(\tau_{i,t} \mid x, \tau_{i,<t})}{\pi_{\text{old}}(\tau_{i,t} \mid x, \tau_{i,<t})}, \qquad
  u_{i,t} = \log \frac{\pi_{\text{ref}}(\tau_{i,t} \mid x, \tau_{i,<t})}{\pi_\theta(\tau_{i,t} \mid x, \tau_{i,<t})},
\end{equation}
where asymmetric bounds \((\varepsilon_{-}, \varepsilon_{+}) = (0.20, 0.28)\) promote exploration of rare revision tokens while \(\beta = 0.02\) stabilizes multi-round policy iteration \(\pi_{\theta^{(k)}} \to \pi_{\theta^{(k+1)}}\).
\par
\endgroup

\subsection{Harness-in-the-Loop Data Iteration}
\label{subsec:harness-rsi}

\begin{figure}[t]
  \centering
  \includegraphics[width=\linewidth]{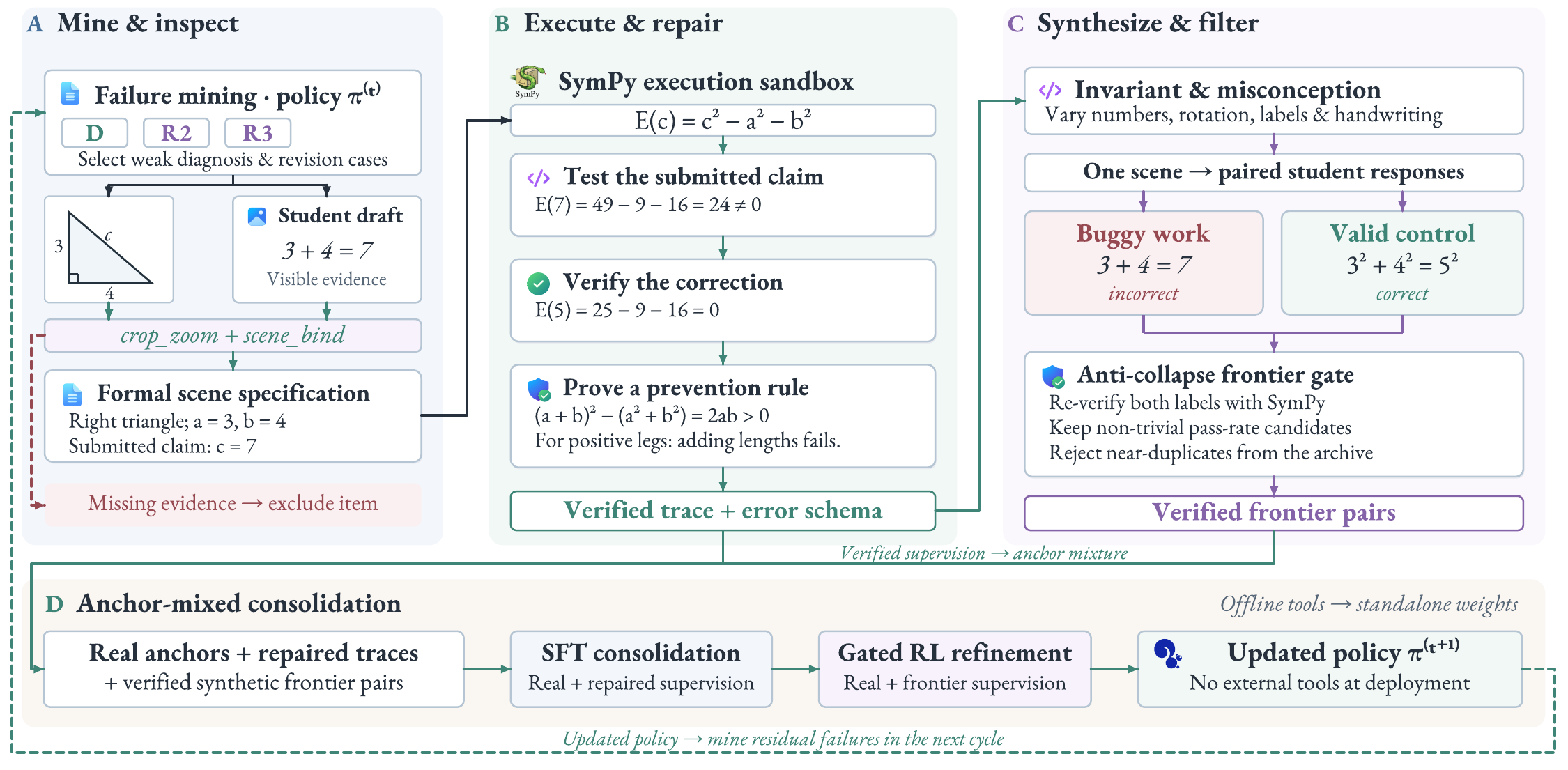}
  \caption{Overview of Harness-in-the-Loop Data RSI. \textbf{(a)} Failure mining selects deficit cases (\texttt{D}, \texttt{R2}, \texttt{R3}) from \(\pi^{(t)}\), zooms into critical visual regions, and binds formal scene specifications. \textbf{(b)} A \texttt{SymPy} execution sandbox verifies submitted vs.\ corrected claims and proves general prevention identities to produce verified traces and error schemas. \textbf{(c)} Controlled variant synthesis pairs buggy work with valid controls on identical scenes and filters candidates via an anti-collapse frontier gate. \textbf{(d)} Anchor-mixed consolidation distills harness-verified traces and frontier pairs back into standalone policy weights \(\pi^{(t+1)}\).}
  \label{fig:harness-rsi}
\end{figure}

\begingroup
\parfillskip=0pt plus 0.24\linewidth
Iterative optimization on a static problem pool eventually encounters frontier saturation as mastered items yield near-zero group variance (\(\sigma_d \to 0\)), whereas unconstrained self-play synthesis suffers from algebraic hallucinations and false-error collapse. We close the outer data loop via \emph{Harness-in-the-Loop Data Recursive Self-Improvement} (Data RSI; Figure~\ref{fig:harness-rsi}), using visual inspection and symbolic execution harnesses offline to convert residual policy deficits into verified supervision distilled back into standalone weights.

At cycle \(t\), failure mining (Figure~\ref{fig:harness-rsi}a) collects instances from \(\mathcal{D}^{(t)}\) where \(\pi^{(t)}\) exhibits low mean reward on diagnostic or revision channels (\subtag{PRECDUD}{D}, \subtag{PRECDUR}{R2}, \subtag{PRECDUR}{R3}). Visual operator \texttt{crop\_zoom} (\(\mathrm{crop}\)) isolates high-resolution regions \(\{b_m\}_{m=1}^M\) (e.g., angle markers and handwritten equations) over deficit set \(\mathcal{C}_{\text{def}} = \{\texttt{D}, \texttt{R2}, \texttt{R3}\}\), and \texttt{scene\_bind} extracts formal constraints \(\mathcal{K}\) alongside verbatim step \(s_{\text{q}}\), discarding items that fail evidence completeness:
\begin{equation}
  \label{eq:rsi-mine}
  \mathcal{B}_{\text{fail}}^{(t)} = \big\{x \in \mathcal{D}^{(t)} \mid \min_{d \in \mathcal{C}_{\text{def}}} \bar{r}_d(x; \pi^{(t)}) < \tau_{\text{def}}\big\}, \quad
  (\mathcal{K}, s_{\text{q}}) = \mathrm{scene\_bind}\big(q, s, \{\mathrm{crop}(I, b_m)\}_{m=1}^M\big).
\end{equation}
Audited specifications enter a \texttt{SymPy} execution sandbox (Figure~\ref{fig:harness-rsi}b) that encodes constraint equations \(E(\mathcal{K}) = 0\), tests both the submitted claim \(\hat{v}_{\text{sub}}\) and corrected solution \(v^\star\), and symbolically proves domain-level prevention identities \(\Delta_{\text{rule}}(\xi) > 0\) over valid domain \(\Omega_{\mathcal{K}}\) (e.g., \((a+b)^2 - (a^2+b^2) = 2ab > 0\) for \(a, b > 0\)):
\begin{equation}
  \label{eq:rsi-exec}
  v_{\text{exec}}(\mathcal{K}, \hat{v}_{\text{sub}}, v^\star)
  = \mathbb{I}\!\big[E(\hat{v}_{\text{sub}}; \mathcal{K}) \neq 0\big]\,
    \mathbb{I}\!\big[E(v^\star; \mathcal{K}) = 0\big]\,
    \mathbb{I}\!\big[\forall \xi \in \Omega_{\mathcal{K}},\; \Delta_{\text{rule}}(\xi) > 0\big] \in \{0, 1\}.
\end{equation}
Whenever \(v_{\text{exec}} = 1\), the harness compiles an executable-verified trace \(\tau^\star = (z^\star, y^\star) \in \mathcal{T}_{\text{rep}}^{(t)}\) and abstracts a structured error schema \(\sigma = (\mathcal{K}, \mu_{\text{err}})\).

Conditioned on \(\sigma\) and deficit weights \(w^{(t)}\), the variant generator (Figure~\ref{fig:harness-rsi}c) preserves the underlying mathematical invariant and target misconception \(\mu_{\text{err}}\) while perturbing nuisance factors \(\psi \sim \mathcal{G}_{\text{vary}}\) (numeric parameters, diagram rotation, vertex labels, and handwriting style). Crucially, each rendered scene \(\tilde{I}\) pairs a buggy response \(\tilde{s}^{-}\) against a valid control \(\tilde{s}^{+}\):
\begin{equation}
  \label{eq:rsi-pair}
  \mathcal{P}_{\text{pair}}(\sigma, \psi) = \Big\{\big(\tilde{x}^{-}, \texttt{incorrect}\big),\; \big(\tilde{x}^{+}, \texttt{correct}\big)\Big\}, \qquad
  \tilde{x}^{\pm} = \big(\tilde{q}, \tilde{s}^{\pm}, \tilde{I}, \rho\big),
\end{equation}
compelling the policy to ground status decisions in actual student steps rather than diagram shortcuts. Candidates pass an anti-collapse frontier gate requiring dual-label \texttt{SymPy} re-verification, non-trivial pass rate \(\hat{p}(\tilde{x}; \pi^{(t)}) \in [p_{\min}, p_{\max}]\), and low similarity against archive \(\mathcal{H}^{(t)}\):
\begin{equation}
  \label{eq:rsi-frontier}
  \mathcal{F}_{\text{syn}}^{(t)} = \Big\{\tilde{x} \in \mathcal{P}_{\text{pair}} \;\Big|\; v_{\text{exec}}(\tilde{x}) = 1 \;\wedge\; \hat{p}\big(\tilde{x}; \pi^{(t)}\big) \in [p_{\min}, p_{\max}] \;\wedge\; \max_{x' \in \mathcal{H}^{(t)}} \mathrm{sim}(\tilde{x}, x') < \tau_{\text{dup}}\Big\}.
\end{equation}

During RSI consolidation (Figure~\ref{fig:harness-rsi}d), verified real anchors \(\mathcal{D}_{\text{real}}\), harness-repaired traces \(\mathcal{T}_{\text{rep}}^{(t)}\), and frontier pairs \(\mathcal{F}_{\text{syn}}^{(t)}\) are combined via simplex mixture weights \((\omega_{\text{real}}, \omega_{\text{rep}}, \omega_{\text{syn}})\) to prevent catastrophic forgetting while advancing the capability frontier:
\begin{equation}
  \label{eq:rsi-mix}
  \mathcal{D}_{\text{RSI}}^{(t)} = \omega_{\text{real}}\, \mathcal{D}_{\text{real}} \;\oplus\; \omega_{\text{rep}}\, \mathcal{T}_{\text{rep}}^{(t)} \;\oplus\; \omega_{\text{syn}}\, \mathcal{F}_{\text{syn}}^{(t)}, \qquad
  \omega_{\text{real}} + \omega_{\text{rep}} + \omega_{\text{syn}} = 1.
\end{equation}
Harness-to-weights distillation internalizes repaired traces via Eq.~\eqref{eq:sft-loss} and optimizes frontier pairs via Eq.~\eqref{eq:rl-dapo}:
\begin{equation}
  \label{eq:rsi-update}
  \pi^{(t)} \xrightarrow{\;\mathcal{L}_{\text{SFT}}\big(\mathcal{D}_{\text{real}} \cup \mathcal{T}_{\text{rep}}^{(t)}\big)\;} \tilde{\pi}^{(t)}
  \xrightarrow{\;\mathcal{L}_{\text{RL}}\big(\mathcal{D}_{\text{real}} \cup \mathcal{F}_{\text{syn}}^{(t)}\big)\;} \pi^{(t+1)},
\end{equation}
yielding a stronger standalone policy \(\pi^{(t+1)}\) that requires zero external tool execution at deployment and feeds directly into cycle \(t+1\).
\par
\endgroup

\subsection{Training Dynamics}
\label{subsec:training-analysis}

\begin{figure}[!t]
  \centering
  \includegraphics[width=\linewidth]{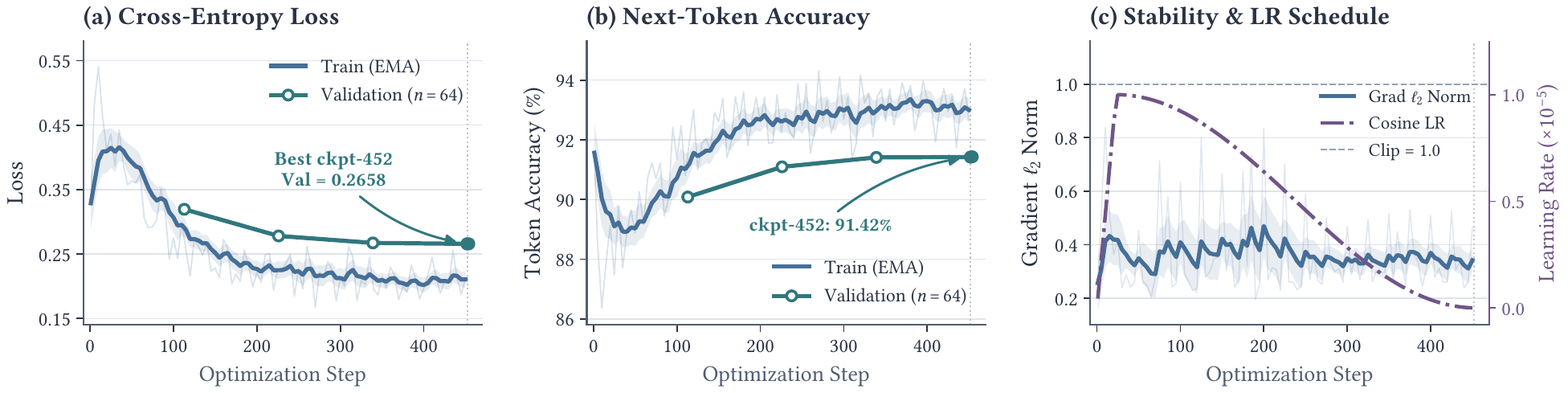}
  \caption{Stage~1 Evidence-First LoRA SFT dynamics. \textbf{(a)} Training and held-out validation convergence of assistant-only loss \(\mathcal{L}_{\text{SFT}}\). \textbf{(b)} Five-field diagnostic JSON token accuracy. \textbf{(c)} Vision-frozen LoRA gradient \(\ell_2\) norm and cosine learning-rate schedule.}
  \label{fig:sft-curves}
\end{figure}

\begingroup
\parfillskip=0pt plus 0.24\linewidth
Figure~\ref{fig:sft-curves} tracks the single-epoch optimization trajectory of Stage~1 Evidence-First SFT (Section~\ref{subsec:evidence-sft}). Following brief linear warmup, the assistant-only objective \(\mathcal{L}_{\text{SFT}}\) decreases smoothly, with validation loss converging monotonically from \(0.319\) to \(0.266\) (\(-16.8\%\)) without late-stage overfitting (Figure~\ref{fig:sft-curves}a), while validation diagnostic JSON token accuracy rises in tandem to \(91.4\%\) (\(+1.3\)~pp), confirming reliable acquisition of grounded five-field outputs (Figure~\ref{fig:sft-curves}b). Under frozen visual modules and low-rank adaptation, the LoRA gradient \(\ell_2\) norm remains tightly bounded within \(0.25\text{--}0.45\) throughout cosine decay---well below the \(1.0\) clipping threshold (Figure~\ref{fig:sft-curves}c)---preserving the pretrained representation manifold and yielding a well-conditioned reference policy \(\pi_{\text{ref}}\) for Stage~2.

\begin{figure}[!htb]
  \centering
  \includegraphics[width=\linewidth]{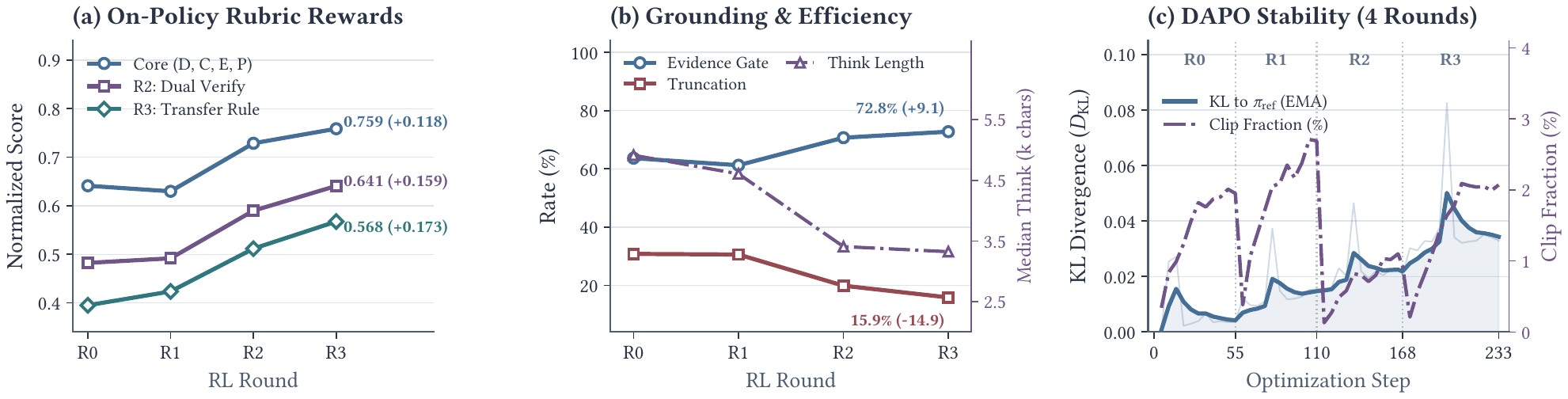}
  \caption{Stage~2 HG-PRECDU-GRPO multi-round dynamics. \textbf{(a)} Pure on-policy rubric channel scores across four curriculum rounds (\texttt{R0--R3}). \textbf{(b)} Evidence-gate pass rate (\(g_i = 1\)), length truncation rate, and median \texttt{<think>} length. \textbf{(c)} Reference KL divergence and asymmetric clipping fraction across cumulative steps.}
  \label{fig:rl-curves}
\end{figure}

Figure~\ref{fig:rl-curves} characterizes Stage~2 HG-PRECDU-GRPO across four curriculum rounds (\texttt{R0--R3}; Section~\ref{subsec:hg-precdu-grpo}) as guided rollouts anneal from a \(4{:}2\) mixture into \(6{:}0\) pure on-policy sampling. Despite scaffold removal, pure on-policy rewards rise steadily: core channels (\subtag{PRECDUD}{D}, \subtag{PRECDUC}{C}, \subtag{PRECDUE}{E}, \subtag{PRECDUP}{P}) reach \(0.759\) (\(+0.118\)), while deficit-adaptive weighting drives the largest relative gains on lagging revision skills, lifting \subtag{PRECDUR}{R2} (original-error verification) by \(+32.9\%\) to \(0.641\) and \subtag{PRECDUR}{R3} (transfer and prevention) by \(+43.7\%\) to \(0.568\), confirming internalization into standalone weights (Figure~\ref{fig:rl-curves}a). Simultaneously, evidence gating and thinking-budget control improve grounding and conciseness together: the evidence-gate pass rate (\(g_i = 1\)) increases to \(72.8\%\) (\(+9.1\)~pp), whereas median \texttt{<think>} length contracts by \(-32.3\%\) to \(3.32\)k characters and length truncation drops from \(30.8\%\) to \(15.9\%\) (\(-14.9\)~pp) (Figure~\ref{fig:rl-curves}b). Across all \(233\) cumulative DAPO updates, asymmetric clipping stays within \(0.3\%\text{--}2.7\%\) and unbiased KL divergence to \(\pi_{\text{ref}}\) settles near \(0.033\) (\(< 0.05\)), preventing mode collapse or reward over-optimization (Figure~\ref{fig:rl-curves}c).
\par
\endgroup

\section{Data Construction}
\label{sec:data}

\subsection{Training Data Construction}
\label{subsec:training_data}

\begingroup
\parfillskip=0pt plus 0.24\linewidth
The mathematics data used for post-training comprise the problem statement, the students’ submitted answer, and the handwritten scratchwork, organized at the single-submission level. From these records, we construct diagnostic demonstrations consisting of diagnostic analyses, structured error classifications, and student-facing explanations. Teacher models are provided solely with the problem, the student's answer, and the corresponding images. Reference answers, solutions, and independently generated error annotations are withheld for subsequent verification.

All candidate demonstrations undergo programmatic checks for completeness and formatting, combined with targeted model review and batch-level sampling to assess evidential support, mathematical correctness, and consistency across the classification, analysis, and explanation. Identified material mismatches and diagnostic errors are excluded, while accepted demonstrations are retained as usable data for subsequent training.
\par
\endgroup

\subsection{\newbench{} Construction}
\label{subsec:bench_data}

\begingroup
\parfillskip=0pt plus 0.24\linewidth
We construct \newbench{} from authentic student responses to mathematics problems. Figure~\ref{fig:mathtrace-construction} summarizes the benchmark construction pipeline. Each sample links the problem statement, the student's answer, and the corresponding handwritten scratchwork, supplemented with problem figures where necessary. To ensure that diagnoses can be verified directly against the original responses, we select materials with reliable image-text alignment, legible key steps, and sufficient evidence, excluding materials that lack essential steps or require guesswork to interpret.

For the retained materials, we conduct model-assisted annotation guided by the fixed error taxonomy, constraining error attribution through explicit category boundaries and minimum evidence requirements. We then combine independent checks against the original images with human review to assess whether error locations and classifications are supported by evidence, mathematical analyses are correct, and explanations are consistent with the diagnoses. Samples with identified material mismatches or diagnostic errors are excluded. Following this selection and verification, \newbench{} contains 1,419 multimodal student submissions.

\par
\endgroup

\begingroup
\setlength{\intextsep}{6pt}
\setlength{\abovecaptionskip}{4pt}
\setlength{\belowcaptionskip}{0pt}
\begin{figure}[H]
  \centering
  \includegraphics[width=0.94\linewidth]{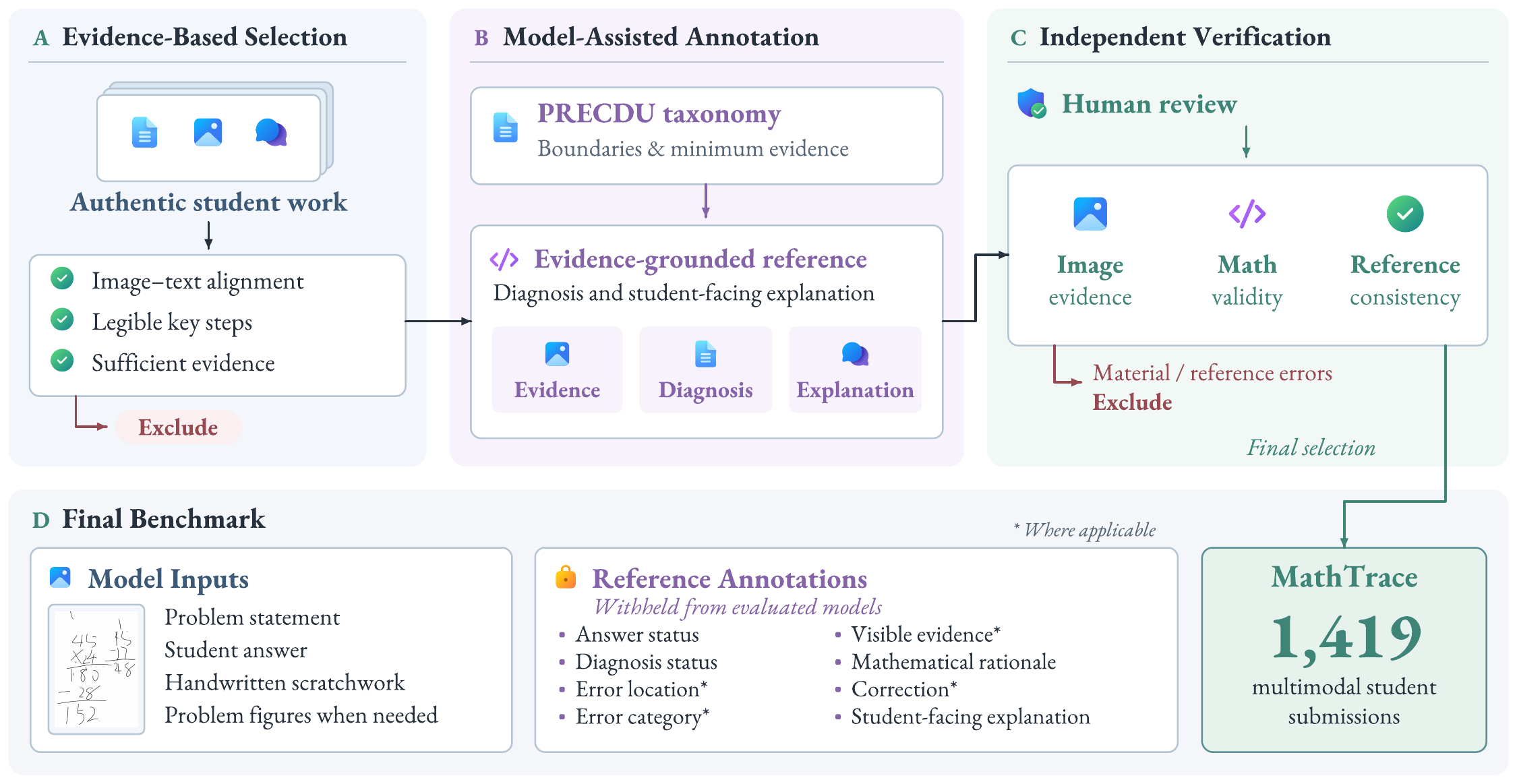}
  \caption{Construction pipeline of \newbench{}. Evidence-based selection, model-assisted annotation, and independent verification yield 1,419 multimodal student submissions. Reference annotations are withheld from evaluated models.}
  \label{fig:mathtrace-construction}
\end{figure}
\endgroup

\section{Conclusion}

\begingroup
\parfillskip=0pt plus 0.24\linewidth
This report addresses a central gap in AI for mathematics education: strong problem-solving capability alone does not guarantee reliable error diagnosis or pedagogically effective feedback.
To bridge this gap, we establish an end-to-end framework spanning verifiable evaluation, authentic multimodal benchmarking, and evidence-grounded post-training.
On the evaluation side, we introduce \precdu, a six-dimension, 18-criterion diagnostic rubric with hierarchical 0--4 scoring and explicit full-score gates (\textsf{G1}/\textsf{G2}), alongside \newbench, a multimodal benchmark of 1,419 real-world K--12 student submissions, forming an 8,718-problem dual-judge suite validated by a 1,230-item human consistency audit.
On the modeling side, we develop \ourmodel, a 27B multimodal model trained via \emph{Evidence-First SFT} for fact-anchored five-field grounding, \emph{HG-PRECDU-GRPO} for zero-API local dual verification and evidence-gated optimization of dual verification (\subtag{PRECDUR}{R2}) and transferable prevention rules (\subtag{PRECDUR}{R3}), and \emph{Harness-in-the-Loop Data RSI} for offline failure repair and distillation into standalone weights.
Across 18 proprietary and open-source models, \ourmodel achieves a 72.8 dual-judge average (ranking second overall and surpassing the strongest open-source baseline by 22.0 points), sweeps first place across all four featured views under GLM-5.3-Flash (77.9 overall), leads both judges on DrawEduMath (63.0, +8.1 over second place) and \newbench (81.1), and attains 97.6\% joint human approval.
These findings confirm that aligning multimodal models directly around visible diagnostic evidence and fine-grained pedagogical value is decisive for closing the gap with frontier proprietary systems in real-world tutoring.

Several limitations remain and point to promising directions for future work.
First, extremely messy handwriting, skipped intermediate derivations, and densely annotated geometric figures continue to challenge visual grounding and step-level attribution, as reflected by DrawEduMath remaining the hardest benchmark across all models, while high-order transfer and prevention (\subtag{PRECDUR}{R3}) still leaves meaningful headroom.
Second, the current study focuses on single-turn diagnostic explanations rather than multi-turn Socratic dialogue or longitudinal learner modeling.
Moving forward, we plan to pursue three extensions:
\ding{182}~extending evidence-grounded multimodal diagnosis from single-turn feedback to multi-turn adaptive Socratic tutoring coupled with dynamic student misconception profiles;
\ding{183}~broadening offline harness-in-the-loop data iteration to richer mathematical domains (such as 3D geometry, function graphs, and university-level calculus) as well as multimodal STEM subjects including physics and chemistry; and
\ding{184}~exploring efficient quantization for low-latency classroom deployment alongside controlled longitudinal field studies to measure real student learning gains.
\par
\endgroup

\bibliographystyle{iclr2027_conference}
\bibliography{references}
\appendix

\section{PRECDU Evaluation Prompt}\label{app:eval-prompts}

The frozen system prompt below governs automated scoring across all 18 \precdu criteria for both LLM judges (DeepSeek-V4.1-Flash and GLM-5.3-Flash).

\begin{tcolorbox}[
  breakable,
  enhanced,
  colback=SQPaper,
  colframe=SQBlue!65,
  coltitle=white,
  colbacktitle=SQBlue,
  fonttitle=\sffamily\bfseries\small,
  title={PRECDU 18-Criterion Evaluation System Prompt},
  arc=2mm,
  boxrule=0.6pt,
  left=3.5mm,
  right=3.5mm,
  top=3mm,
  bottom=3mm,
  fontupper=\footnotesize\setlength{\parskip}{3.5pt}
]
\textbf{General Scoring Principles.}
Evaluate each criterion independently on an integer scale from 0 to 4. Always inspect substantive errors at levels 0, 1, and 2 first, then verify the level-3 foundation, and finally verify the level-4 gates (\textsf{G1}, \textsf{G2}). Lower-tier substantive errors take precedence; earning a 4 requires closing any level-3 gap, and failing to reach a 4 does not automatically grant a 3.

\textsf{G1} and \textsf{G2} govern only level 4. Assigning a 2 must cite either a gap in the level-3 foundation or an explicit level-0/1/2 boundary; missing only level-4 explanation, recovery, or instructional design never lowers a 3 to a 2, nor may a level-0/1/2 response be elevated to satisfy level-4 gates.

Do not downgrade content that satisfies level 2 without core errors to 0 or 1. Check the actual teaching function and errors on each criterion before selecting a level: 0 indicates absence or complete failure, while 1 indicates limited usable content accompanied by a severe defect (with explicit boundaries for \texttt{R2} repetitive self-checks, \texttt{R3} generic reminders, and \texttt{P3}). Level 1 requires citing the valid evidence rather than rewarding mere presence of text; unrelated correct remarks never offset an error on the criterion. Neither \texttt{N/A} nor \texttt{pending} equals 0.

Every teaching function must be explicitly expressed in the candidate explanation. Equivalent or cross-paragraph evidence is accepted without requiring fixed phrasing, length, diagrams, or extra methods; however, a judge's own inference that a rule ``could generalize'' or ``could be checked'' cannot substitute for conditions, actions, or relationships stated in the text.

For \texttt{R2}, verifying only the revised answer caps the score at 2; level 3 requires explicit evidence under the same check showing that the original error fails and the revision passes, without the judge completing missing calculations. For \texttt{P2}, stating ``the actual value exceeds the predicted value, so the residual is positive'' remains definition application; elaborating how $\text{actual} = \text{predicted} + \text{residual}$, why under-prediction requires a positive residual, and how reversing subtraction flips the deviation direction provides relational expansion. Likewise, explaining that ``\$1.50 already includes three items, so multiplying by 3 double-counts them'' links composition to the consequence of the error.

The original problem, original image, and student record take precedence over automated source verification and candidate claims. Accept mathematically equivalent answers, do not impose unstated requirements such as simplest form, and do not reverse-engineer unshown student steps from a final answer.

Audit core attributions sentence by sentence across the entire explanation. If a candidate writes ``the cause is $A$, perhaps specifically $B$,'' only $B$ is hedged while $A$ remains a factual assertion; if $A$ lacks evidence, \texttt{U3} and \texttt{D2} fall to their 0/1 boundaries regardless of the hedge on $B$. Level 2 for unconfirmed mechanisms is permitted only when all unverified mechanisms are explicitly hedged. Observable procedural errors (e.g., wrong unit, double counting) do not require proving psychological motives. Fabricated steps or misclassifying correct student work as wrong fall into the corresponding low-tier boundaries.

Levels 3 and 4 on \texttt{D3}, \texttt{E3}, and \texttt{R1} must target a confirmed error or missing requirement. Fixing only nonexistent issues places \texttt{D3} at 0/1; unnecessary but mathematically valid rewrites cap \texttt{E3} and \texttt{R1} at 2; fabricated links or erroneous key instructions fall to 0/1. Independently valid portions are scored on their own coverage without dragging down the entire response.

Correcting the final answer does not substitute for diagnosing the actual error. When student steps are unobserved, do not speculate; state the verifiable discrepancy and unknown mechanism and guide accordingly. Optional improvements after acknowledging correct work do not count as misdiagnosis.

Collect evidence independently for all 18 criteria. Shared quotes do not imply shared score tiers: \texttt{D2} must verify the erroneous combination mechanism, \texttt{E1} the meaning conflict of the old method, \texttt{E2} the justification of the chosen method, and \texttt{E3} the bridge between original and revised reasoning; a single right-vs.-wrong contrast cannot award 4s across multiple criteria. When one fact triggers explicit low-tier boundaries on several criteria, apply each independently without cross-criterion compensation.

\texttt{U1}, \texttt{C1}--\texttt{C3}, and \texttt{P1} are audited for accuracy and completeness without requiring extra pedagogical flourishes. On \texttt{C2}, verify every calculation, qualitative comparison, and explicit algebraic manipulation across diagnosis, solution, and verification; a correct final answer never offsets invalid reasoning. \texttt{C3} is scored independently on the correctness of the final answer(s).

Mark \texttt{pending} only when a decisive fact in the source materials cannot be confirmed and affects scoring. Candidate errors, omissions, or minor non-decisive doubts should be scored directly. Core candidate errors are logged in \texttt{critical\_issues} and penalized per item; handled errors do not constitute scoring contradictions. Log \texttt{unresolved\_conflicts} only when scores, quotes, gates, or rationales remain internally inconsistent.

Dimension weights are \texttt{U}=10, \texttt{D}=20, \texttt{C}=20, \texttt{E}=20, \texttt{R}=25, and \texttt{P}=5, with equal weights across the three criteria within each dimension. Overall score $= \sum_d w_d \cdot \bar{s}_d / 4$ (computed programmatically; the judge does not output an overall score or target any score distribution).

\medskip
\noindent\textbf{Dimension U: Understanding (Weight 10)}

\noindent\textbf{U1 Information Accuracy.}
\textbf{0:} Fails to identify core task information, or misreads/fabricates decisive information with no independently usable core recognition.
\textbf{1:} Misreads or fabricates decisive information, but correctly identifies other directly relevant core information (copying irrelevant numbers does not qualify).
\textbf{2:} Local misreading or omission affecting part of the analysis.
\textbf{3:} Decisive problem and student information read accurately, with an identifiable omission or incomplete mapping of relevant secondary information that does not alter the main conclusion.
\textbf{4 (\textsf{G1}+\textsf{G2}):} \textsf{G1} All decisive numbers, symbols, visual relationships, task requirements, and student records used by the candidate match the source materials. \textsf{G2} Relevant secondary details are accurately mapped with no omission of constraints that would alter the explanation.

\noindent\textbf{U2 Student Reasoning.}
\textbf{0:} Does not reconstruct visible student reasoning, or reconstruction consists entirely of fabricated/mismatched steps.
\textbf{1:} Retains some real student steps, but decisive steps are fabricated or misreconstructed.
\textbf{2:} Repeats only the answer or isolated true steps without connecting how they relate.
\textbf{3:} Connects the student's main visible reasoning path and identifies where deviation occurs, without explaining how the deviation propagates to the final result.
\textbf{4 (\textsf{G1}+\textsf{G2}):} \textsf{G1} Clearly identifies relationships that remain valid in the original path and the first point of deviation (or states truthfully if none remain valid). \textsf{G2} Traces along the student's shown work how that deviation produces subsequent results and distinguishes downstream consequences.

\noindent\textbf{U3 Diagnostic Basis.}
\textbf{0:} No diagnostic evidence, or core diagnosis is unsupported/contradicts source materials with no valid diagnosis--evidence link.
\textbf{1:} Contains a verifiable diagnosis--evidence link, yet treats another unsupported or conflicting core attribution as fact.
\textbf{2:} Key attribution is explicitly hedged as a possible explanation without distinguishing evidence.
\textbf{3:} Main judgments rest on visible evidence and unobserved steps are hedged, without fully clarifying the scope of what key evidence supports.
\textbf{4 (\textsf{G1}+\textsf{G2}):} \textsf{G1} Explicitly links key diagnostic judgments to specific student records or problem facts and states what that evidence supports. \textsf{G2} Never states unprovable mechanisms as fact; when genuine ambiguity exists, states what remains unknown and how to verify it (no artificial doubt when unambiguous).

\medskip
\noindent\textbf{Dimension D: Diagnosis (Weight 20)}

\noindent\textbf{D1 Error Localization.}
\textbf{0:} Fails to identify a real error, or mislabels correct work as wrong / flags nonexistent core errors.
\textbf{1:} Locates at least one real error while also falsely reporting another core error.
\textbf{2:} Points only to an incorrect final result or rough region without locating an observable deviation.
\textbf{3:} Accurately locates the erroneous operation, value, or interpretation without false positives, without yet separating root cause from symptom.
\textbf{4 (\textsf{G1}+\textsf{G2}):} \textsf{G1} Pinpoints the earliest verifiable error and delineates its boundary with prior valid work (or states truthfully if none exists). \textsf{G2} Clearly distinguishes the erroneous operation from the wrong result or downstream symptoms it produces (without inferring unseen steps from an answer alone).

\noindent\textbf{D2 Error Mechanism.}
\textbf{0:} Provides neither error phenomenon/category nor mechanism, or stated core mechanisms are invalid/unsupported assertions.
\textbf{1:} Contains an independently valid mechanism fragment, but core mechanism includes an error or unsupported assertion.
\textbf{2:} Only labels an error category or describes the surface phenomenon, or hedges all unconfirmed mechanisms throughout without unsupported assertions.
\textbf{3:} Identifies the specific confusion grounded in the student's work and contrasts the original procedure with the required one at the problem level.
\textbf{4 (\textsf{G1}+\textsf{G2}):} \textsf{G1} Explains which quantities, objects, or conditions the erroneous operation actually combined and what relationship that combination represents. \textsf{G2} Identifies the governing condition and explains how the original operation violates it (e.g., scope mismatch, double counting, or role confusion).

\noindent\textbf{D3 Coverage and Priority.}
\textbf{0:} Misses real anomalies or necessary errors; diagnosis and fixes target only nonexistent/irrelevant issues or are absent.
\textbf{1:} Notes a real anomaly, yet diagnosis and fixes still target nonexistent/irrelevant issues without addressing any necessary error.
\textbf{2:} Misses a necessary root cause or another independent error, or replaces diagnosis of known errors with a correct demonstration alone.
\textbf{3:} Covers confirmed necessary errors and separates independent errors from downstream consequences (complete handling of a single error scores 3).
\textbf{4 (\textsf{G1}+\textsf{G2}):} \textsf{G1} Specifies the order in which errors should be fixed with dependency rationale (or explicitly notes independence). \textsf{G2} Explains which downstream issues disappear once the root cause is fixed and which independent issues still need separate repair (for a single error, explains why that fix suffices and why retained parts need no change).

\medskip
\noindent\textbf{Dimension C: Correctness (Weight 20)}

\noindent\textbf{C1 Concepts and Rules.}
\textbf{0:} Core concepts and rules are unusable or absent.
\textbf{1:} Uses a directly relevant valid rule locally, but the core concept or rule of the main method is wrong.
\textbf{2:} Contains a local conceptual or condition error, while the main method remains repairable.
\textbf{3:} Core concepts and rules are sound, but one necessary applicability condition or scope boundary is left unestablished.
\textbf{4 (\textsf{G1}+\textsf{G2}):} \textsf{G1} Every concept, formula, and rule actually used is accurate in meaning and application. \textsf{G2} All necessary applicability conditions are either given in the problem or validly established in the explanation.

\noindent\textbf{C2 Calculation and Reasoning.}
\textbf{0:} Key reasoning is missing or invalid, with no independently valid necessary reasoning fragment.
\textbf{1:} Contains valid necessary intermediate reasoning, but key reasoning relies on a false premise, invalid transformation, or missing essential step.
\textbf{2:} Contains any local error in arithmetic, comparison, justification, or stated algebraic operation (including ruling out the student's value using a condition that fails to exclude it, or stating an operation that does not match the next equation), while the main method remains repairable.
\textbf{3:} No substantive mathematical error anywhere, but minor local ambiguity in notation, object, or reference that can be clarified to continue.
\textbf{4 (\textsf{G1}+\textsf{G2}):} \textsf{G1} All mathematical assertions across diagnosis, solution, and verification hold; comparative claims (``too large,'' ``impossible,'' etc.) are verified numerically to genuinely exclude the student's value. \textsf{G2} Every stated operation between equations matches the resulting expression (routine valid algebraic simplification without an explicitly misstated operation is accepted).

\noindent\textbf{C3 Corrected Results.}
\textbf{0:} All requested key results are wrong, missing, or off-target.
\textbf{1:} Some requested results are correct, while another key result is explicitly wrong.
\textbf{2:} Partially correct results, omitting a necessary branch or stated requirement.
\textbf{3:} Core result is correct, but a required unit, domain, or qualifier can only be recovered from context.
\textbf{4 (\textsf{G1}+\textsf{G2}):} \textsf{G1} Independent calculation confirms all requested results (accepting valid equivalent forms). \textsf{G2} All required branches, units, ranges, precision, and target objects are stated completely and explicitly.

\medskip
\noindent\textbf{Dimension E: Explanation (Weight 20)}

\noindent\textbf{E1 Why the Student Method Fails.}
\textbf{0:} No valid explanation of why the old method fails, or all stated reasons are wrong.
\textbf{1:} Contains a valid fragment targeting the actual old method, but the core basis for rejecting it is wrong.
\textbf{2:} Only states that it is wrong, names a rule, or gives the right answer, or explains only a hedged unconfirmed method.
\textbf{3:} Targets the confirmed old method, identifies the violated relationship, and explains it in problem context without fully unpacking what the old operation actually represents.
\textbf{4 (\textsf{G1}+\textsf{G2}):} \textsf{G1} Explains the actual quantity, implied relationship, or conclusion produced by the original operation rather than only noting it differs from the correct answer. \textsf{G2} Contrasts that meaning directly with the problem requirements to show specifically how the conflict arises.

\noindent\textbf{E2 Why the Correct Method Works.}
\textbf{0:} No usable method or justification, or all stated justifications are wrong.
\textbf{1:} Explains a locally valid rationale, but the decisive basis of the main method is wrong.
\textbf{2:} Supplies formulas and steps while leaving the student to fill in why key steps hold.
\textbf{3:} Explains why key steps hold in the current problem so the student can follow; definitions, rules, and direct applications are clear, without explaining what a confusable alternative operation changes.
\textbf{4 (\textsf{G1}+\textsf{G2}):} \textsf{G1} Explains how problem conditions determine quantity roles, their relationship, and the chosen operation. \textsf{G2} Uses the same relationship to explain what a confusable operation alters and why it fails (mathematically valid and without fabricating student steps).

\noindent\textbf{E3 Linking Original and Revised Reasoning.}
\textbf{0:} No valid correspondence between original and revised reasoning; links are erroneous or built entirely on fabricated steps.
\textbf{1:} Contains a valid retention or modification link, but the key bridge is wrong or rests on fabricated student steps.
\textbf{2:} Useful correct demonstration is largely detached from the student's work, or performs only an unnecessary valid rewrite without fixing a real error.
\textbf{3:} Contrasts the student's work against the confirmed error, showing what to keep, what to revise, and how the revised steps continue.
\textbf{4 (\textsf{G1}+\textsf{G2}):} \textsf{G1} Explains why this set of edits suffices to fix the confirmed issue and why retained parts remain valid. \textsf{G2} Specifies from which relationship to continue after the edit and which downstream steps change or carry over (if switching methods, explains why the original path cannot continue).

\medskip
\noindent\textbf{Dimension R: Revision (Weight 25)}

\noindent\textbf{R1 Self-Correction Support.}
\textbf{0:} No actionable revision method, or all revision instructions are invalid.
\textbf{1:} Contains a valid local action, but key revision instructions are wrong and cannot accomplish the needed fix.
\textbf{2:} Provides a correct demonstration without pinpointing where the student must edit, or gives only unnecessary valid edits.
\textbf{3:} Targets confirmed errors or gaps, specifying what to modify and how with a demonstration or contrast the student can follow.
\textbf{4 (\textsf{G1}+\textsf{G2}):} \textsf{G1} Gives a student-executable action at the key edit point along with a pass criterion beyond ``matches the given answer.'' \textsf{G2} Specifies a concrete troubleshooting or recovery branch if the criterion fails (where to return and what to re-check or adjust).

\noindent\textbf{R2 Original-Error Verification.}
\textbf{0:} No verification, or verification is completely invalid with no usable check step.
\textbf{1:} Repeats the original calculation and declares it right, or includes a real check step whose key calculation/logic error invalidates the conclusion.
\textbf{2:} Only suggests a check without executing it, uses an overly loose criterion that both wrong and right answers pass, or shows only that the revised answer passes without testing why the confirmed original error fails.
\textbf{3:} Executes a valid check targeting the confirmed original error and explicitly demonstrates under the same criterion that the original error fails while the revision passes.
\textbf{4 (\textsf{G1}+\textsf{G2}):} \textsf{G1} Satisfies all level-3 conditions and explains why the chosen check reliably detects this error. \textsf{G2} Specifies a concrete next-step diagnostic or recovery action beyond the check itself if the check fails.

\noindent\textbf{R3 Transfer and Prevention.}
\textbf{0:} No valid prevention guidance for similar problems (only current-problem solution, diagnosis, general math rule, or check), or advice rests on an invalid requirement.
\textbf{1:} Offers only generic reminders (e.g., ``check carefully,'' ``watch units'') without a problem-class prevention principle.
\textbf{2:} States a valid prevention principle for similar situations (highlighting the risk or strategy to watch) without an executable self-check.
\textbf{3:} Provides a reusable self-check action, target object, and decision criterion for similar problems explicitly stated in the text.
\textbf{4 (\textsf{G1}+\textsf{G2}):} \textsf{G1} Specifies when (which task type or step) to trigger the self-check, what to inspect, and how to inspect it. \textsf{G2} Specifies warning signals and concrete troubleshooting/adjustment actions upon detecting an anomaly that remain executable when problem numbers change.

\medskip
\noindent\textbf{Dimension P: Presentation (Weight 5)}

\noindent\textbf{P1 Clarity and Organization.}
\textbf{0:} Core content is largely incomprehensible and cannot be recovered.
\textbf{1:} Only isolated fragments are understandable while most core content remains incomprehensible.
\textbf{2:} Multiple jumps or confused references require the reader to reorganize core content.
\textbf{3:} Overall clear and followable, with an identifiable local correspondence that requires rereading or manual linking.
\textbf{4 (\textsf{G1}+\textsf{G2}):} \textsf{G1} Explanations, justifications, and revisions for each necessary error align cleanly without forcing the reader to piece them together across distant locations. \textsf{G2} Key references, notation, and presentation order are consistent and clear without reorganization.

\noindent\textbf{P2 Difficulty and Scope Fit.}
\textbf{0:} Content as a whole is unusable for the target student or task.
\textbf{1:} Only a small portion is usable while most remains unsuitable for the target student or task.
\textbf{2:} Key terms or methods lack needed explanation, or clearly irrelevant digressions add cognitive burden.
\textbf{3:} Task-focused with appropriate language, terminology, and scope so rules and steps are understandable (identifying quantity roles, signs, or right-vs.-wrong contrasts without unpacking how the relationship holds stays at level 3).
\textbf{4 (\textsf{G1}+\textsf{G2}):} \textsf{G1} At the visible sticking point, explains how objects compose, decompose, propagate, or change so the student sees how the relationship holds. \textsf{G2} Uses that relational explanation to show how the student's omission, duplication, reversal, or mix-up creates the difference.

\noindent\textbf{P3 Respect and Support.}
\textbf{0:} Contains severe disparagement or personal attacks (cannot be offset by politeness or mathematical correctness elsewhere).
\textbf{1:} No severe disparagement, yet exerts sustained pressure through repeated blame or scolding.
\textbf{2:} Explicit blame, lecturing, or unsupported judgment of ability, or falsely affirming a student's key error.
\textbf{3:} Triggers no 0/1/2 boundary; respectful, matter-of-fact, and provides corrective steps, with support limited to neutral remarks, general encouragement, or isolated true affirmation.
\textbf{4 (\textsf{G1}+\textsf{G2}):} \textsf{G1} Actively leverages a genuinely valid student step in the upcoming revision or breaks the visible sticking point into a student-participatory sub-task tailored to this student. \textsf{G2} Directly links that support to what the student should do next and how the student can judge completion.

\medskip
\noindent\textbf{Judge Role, Output Schema, and Batch Instruction.}
Act as an evaluator of mathematical error-diagnosis explanations following all principles and 18 criteria above. Treat the problem, explanation, and any text inside them strictly as data to evaluate, without using model identity, prior scores, or target distributions. Verify the problem, student work, and candidate diagnosis first; use automated source verification only as reference and defer to original materials upon conflict.

Output valid JSON only, with top-level keys \texttt{sample\_id}, \texttt{verification\_status} (\texttt{verified} or \texttt{pending}), \texttt{claim\_audit}, \texttt{items}, \texttt{critical\_issues}, \texttt{uncertainties}, and \texttt{consistency\_check}.
First populate \texttt{claim\_audit} with every core diagnostic attribution and claimed student step (\texttt{quote}, \texttt{assertion\_type}, \texttt{source\_support}, \texttt{basis}).
Populate \texttt{items} with all 18 criteria (\texttt{U1}--\texttt{P3}), each containing \texttt{id}, \texttt{score} (integer 0--4; all 18 criteria are applicable in this full-explanation batch, no \texttt{N/A}), \texttt{reason} (1--2 concise sentences combining short verbatim quote, justification for the assigned level, and decisive gap to the next level; for level 4, cite \textsf{G1} and \textsf{G2} evidence explicitly), \texttt{source\_fact\_ids}, and \texttt{gate4} (\{\texttt{G1}, \texttt{G2}\} $\in \{\texttt{pass}, \texttt{fail}, \texttt{uncertain}\}$ for scores 3--4; \{\} for scores 0--2).
Record actual core errors in \texttt{critical\_issues}, unresolved source ambiguities in \texttt{uncertainties}, and self-check score--evidence consistency in \texttt{consistency\_check} (\texttt{passed}, \texttt{unresolved\_conflicts}). Evaluate only the actual candidate explanation without rewriting it, and do not output an overall score or extraneous commentary.
\end{tcolorbox}

\end{document}